\documentclass[10pt,twocolumn,letterpaper]{article}
\usepackage[pagenumbers]{cvpr}
\usepackage{microtype}
\def\confName{CVPR}
\def\confYear{2027}
\usepackage[T1]{fontenc}
\usepackage{amsmath,amssymb,mathtools,amsthm}
\usepackage{graphicx,booktabs,tabularx,array}
\usepackage{xcolor}
\usepackage{tikz}
\usetikzlibrary{arrows.meta,positioning,fit,backgrounds}
\usepackage{algorithm,algpseudocode}
\definecolor{cvprblue}{rgb}{0.21,0.49,0.74}
\usepackage[breaklinks,colorlinks,allcolors=cvprblue]{hyperref}
\hypersetup{pdftitle={ReelBranch: Reinforcement Learning for Long-Horizon Agentic Video Generation},pdfauthor={Hao Shi, Yongxin Guo, Xingyuan Bu, Shilong Li, Hao Zhou, Kai Fan, Qiangpeng Yang, Shilei Wen}}
\usepackage{url}
\makeatletter
\providecommand{\theHALG@line}{}
\renewcommand{\theHALG@line}{\theHalgorithm.\arabic{ALG@line}}
\makeatother

\title{ReelBranch: Reinforcement Learning for Long-Horizon Agentic Video Generation}
\author{Hao Shi\thanks{Equal contribution.} \quad Yongxin Guo\footnotemark[1] \quad Xingyuan Bu\footnotemark[1]\hspace{0.35em}\thanks{Corresponding author.} \quad Shilong Li\footnotemark[1]\\
Hao Zhou \quad Kai Fan \quad Qiangpeng Yang \quad Shilei Wen\\
Tsinghua University\\
The Chinese University of Hong Kong, Shenzhen\\
Beijing University of Posts and Telecommunications}
\newcommand{\method}{ReelBranch}
\newcommand{\E}{\mathbb{E}}

\newcommand{\clip}{\operatorname{clip}}

\definecolor{ctblue}{HTML}{285A83}
\definecolor{ctgreen}{HTML}{377466}
\definecolor{ctgray}{HTML}{F2F4F6}
\newcolumntype{Y}{>{\centering\arraybackslash}X}

\begin{document}
\maketitle

\begin{abstract}
In long-horizon agentic video generation, terminal rewards provide limited supervision for individual tool calls. Direct evaluation of alternative actions requires rendering and scoring multiple videos. We propose ReelBranch, a reinforcement learning framework that enables local credit assignment and policy updates before the corresponding videos are complete. At each training checkpoint, ReelBranch compares alternative arguments for the same tool using similarity-weighted estimates from a frozen bank of scored continuations. CacheTree clusters semantically similar paths to allocate a fixed branching budget. AsyncFlow overlaps policy updates with background rollouts whose scores inform subsequent comparisons. We derive conditional bounds on reward estimation error and its effect on local advantages. ReelBranch RL ranks first among nine configurations on all three metrics, improving over the base model Qwen3.8-27B by \textbf{4.64}, \textbf{5.28}, and \textbf{4.08} points on VBench (6D), ViMax-Bench, and VBench-Long (6D), respectively.

\end{abstract}

\section{Introduction}
\label{sec:introduction}

A video agent writing a scene script must decide how the action unfolds across shots. The consequences of that choice may surface much later, when the agent has generated the assets, rendered the clips, and assembled the video. In one four-shot workflow we audited, 25 further branchable decisions followed the initial story choice before the video was ready for evaluation (Section~\ref{sec:workflow_length}). A low score at that point leaves open whether the agent should have changed the story, the script, or a later generation prompt.

Video agents interleave planning with tool calls, following the broader pattern of reasoning and acting in language agents~\citep{yao2023react}. VideoDirectorGPT plans scenes for generation~\citep{lin2024videodirectorgpt} and MovieAgent coordinates production through hierarchical planning~\citep{wu2025movieagent}. Recent work trains script generation and workflow routing~\citep{mu2026script,li2026frameworkers}, while VideoWeaver refines reusable skills from execution feedback~\citep{wei2026videoweaver}. For reinforcement learning (RL), a natural comparison would hold the story and available assets fixed, vary only the script, and evaluate each resulting video. That entails generating frames, synthesizing clips, and scoring the assembled videos. Saving the shared history avoids repeating the work up to the script, but leaves these downstream costs intact.

The difficulty is to obtain feedback that is both local to the decision and available in time for learning. NEWTON uses the same trajectory advantage across planning cycles~\citep{feng2026newton}. Tree-GRPO and BPO branch to obtain finer-grained feedback~\citep{ji2025treesearch,he2026bpo}. BranPO compares continuations from shared prefixes~\citep{zhao2026branpo}, and RTPO fixes downstream policies during turn-wise updates~\citep{li2026rtpo}. Systems can also reuse matching tool executions~\citep{kumar2026tvcache}, overlap generation with learning~\citep{fu2025areal}, or train with one rollout per prompt~\citep{hou2026sao}. Consider, however, two new scripts for which neither video exists. A saved prefix tells us where to resume each script. It does not tell us which script to favor.

\emph{Can a video agent compare new decisions before their own videos finish?} In \method{}, we separate the feedback used for the current update from the executions that supply future feedback. At a saved checkpoint, the actor samples alternatives for the same pending tool. Each alternative retrieves previously scored continuations from one frozen bank and weights them by argument similarity. Two scripts can therefore draw on the same completed videos yet assign them different weights. Freezing the bank keeps a video that finishes midway from changing the evidence for only some siblings. The trainer can then update the policy on the proposed arguments while new executions run in the background. Only completed evaluations add scores to the bank. This prevents the actor's own estimates from serving as observations in subsequent comparisons.

The reliability of a local comparison depends on how estimation errors differ across actions. If the estimates for two scripts share an additive error, their difference is unchanged. An error that favors one script over the other can reverse the preference. We therefore analyze how these errors affect action rankings and local advantages.

We make three contributions.
\begin{itemize}
    \item \textbf{Local credit assignment.} We compare tool arguments at a common checkpoint using retrieved terminal outcomes. We show how variation in estimation error across siblings controls the error in their relative advantages (Sections~\ref{sec:reuse} and~\ref{sec:siblings}, Appendix~\ref{app:theory_advantage}).
    \item \textbf{Budgeted exploration.} CacheTree clusters executed paths and allocates further branching to representative checkpoints while retaining completed outcomes for reuse (Section~\ref{sec:build}).
    \item \textbf{Asynchronous learning.} AsyncFlow admits groups once reward availability and forward probabilities are known, subject to a policy-version bound. New video completion is outside this dependency (Section~\ref{sec:async}).
\end{itemize}

ReelBranch RL ranks first among nine configurations on three video-quality measures (Section~\ref{sec:video_quality}). To examine how the feedback arises, we also compare semantic and uniform weighting on the same retrieved candidates. This comparison asks whether different arguments at the same checkpoint receive different scores.

\section{Problem and Training Protocol}
\label{sec:problem}

A task $x$ consists of a creative brief, input assets, and output constraints. The video agent alternates between decisions and tool execution~\citep{yao2023react}, producing a trajectory $\tau$ and a terminal video. We measure the realized horizon by new argument decisions at the six branchable tool classes (Appendix~\ref{app:horizon_definition}). Status polling and execution bookkeeping do not count. One audited four-shot execution contains 26 such decisions and an asset-linked path of eight generation decisions across all four shots (Section~\ref{sec:workflow_length}). This selected trace illustrates the task structure; it is not a benchmark-wide horizon estimate.

A recoverable checkpoint $c$ stores the history, artifacts, tool state, and pending call needed to resume this trajectory. Given the observation $s(c)$, the actor generates arguments $a$ for the pending tool $u(c)$. Our objective trains these arguments; it does not train tool selection.

After the selected action is executed, a continuation agent $\mu$ completes the workflow. We hold the submitted continuation configuration fixed within each collection context; the analysis assumes a fixed $\mu$ (Appendix~\ref{app:manifest}). The fixed rubrics evaluator assigns the normalized terminal score $r_{\mathrm{term}}(x,\tau)\in[0,1]$; its configuration is part of the collection context.
 The local objective is to increase the expected terminal score obtained by choosing an action at $c$ and continuing with $\mu$:
\begin{align}
Q^\mu(c,a)&=\E\bigl[r_{\mathrm{term}}(x,\tau)\mid c,a,\text{continuation }\mu\bigr],
\label{eq:qmu}\\
J_{\mathrm{local}}(\theta;\mu,d_{\mathcal C})
&=\E_{c\sim d_{\mathcal C}}\E_{a\sim\pi_\theta(\cdot\mid s(c),u(c))}[Q^\mu(c,a)].
\label{eq:local}
\end{align}

Here $d_{\mathcal C}$ samples eligible checkpoints from the validated source collection $\mathcal C$. Computing $Q^\mu$ directly would require completing new trajectories. In practice, we train with a reward $R_g(c,a)$ computed from the frozen outcome bank under a fixed scoring configuration (Section~\ref{sec:reuse}). Its rubrics term estimates $Q^\mu$; the combined reward is neither a new terminal observation nor $Q^\mu$ itself. The policy update applies only to the proposed action tokens, with the history and continuation excluded from the gradient.

At deployment, the learned policy makes successive decisions from the task root under a workflow protocol $\mathcal W(\pi_\theta)$, giving the objective $J_{\mathrm{deploy}}(\theta)=\E_{x,\tau\sim\mathcal W(\pi_\theta)}[r_{\mathrm{term}}(x,\tau)]$. Two gaps separate this objective from practical local training: retrieved rewards may misestimate action values, and composing learned decisions changes both future actions and the states visited. The evaluation protocol treats feedback accuracy and deployment performance as separate questions. Appendix~\ref{app:protocol} details the collection context and checkpoint restoration.

\section{\method{}}
\label{sec:method}

\begin{figure*}[t]
\centering
\includegraphics[width=\linewidth]{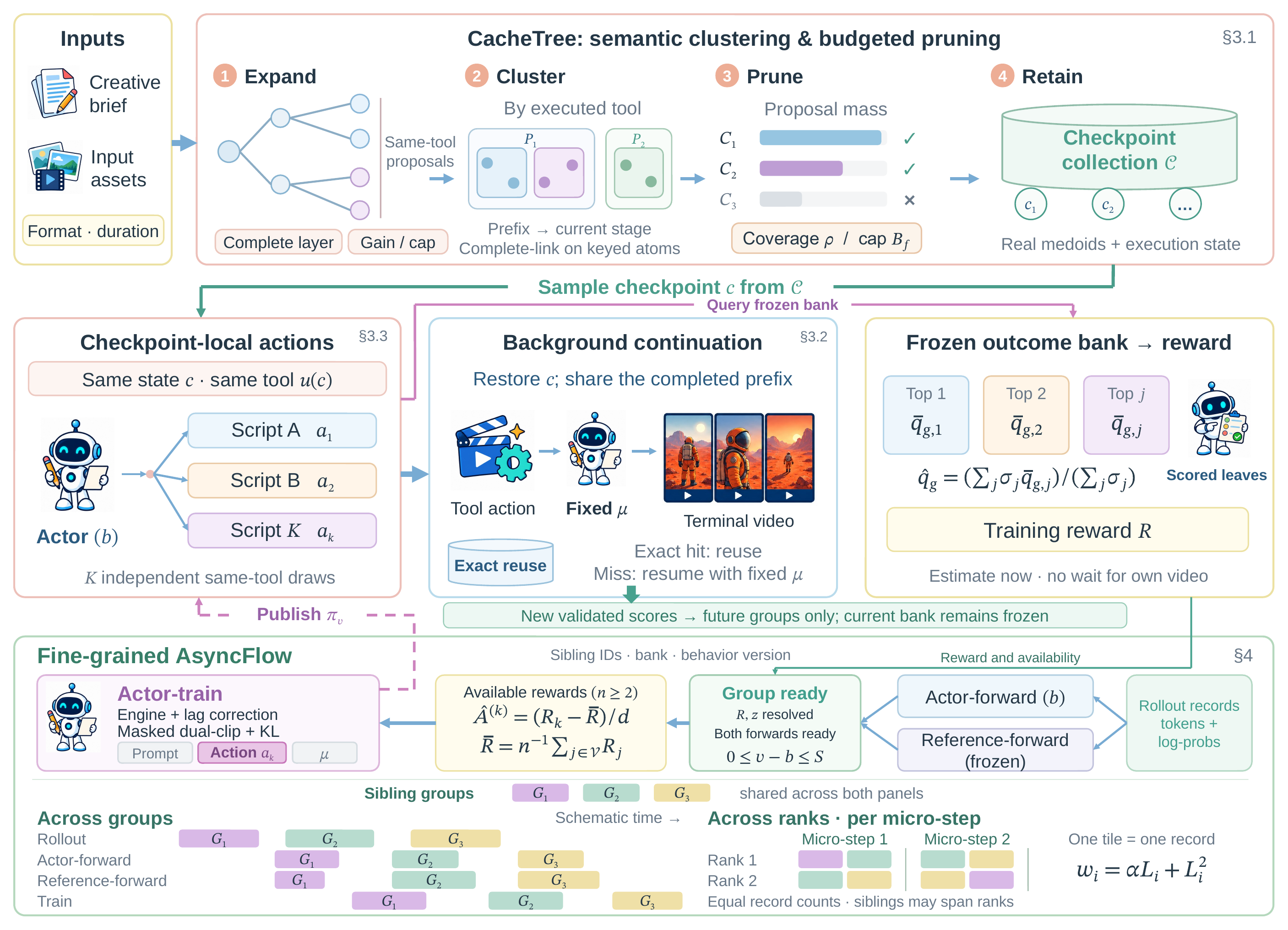}
\caption{ReelBranch builds recoverable checkpoints by clustering and pruning executed paths. Sibling actions at a checkpoint query the same frozen outcome bank. Background executions replenish the bank for later groups. AsyncFlow joins resolved reward availability and both forward results before admitting a sibling group within the version-lag bound. Four worker pools overlap across groups, and siblings may span ranks during compute balancing. Timing blocks are schematic. The advantage shown applies to $n\geq2$ available rewards.}

\label{fig:overview}
\end{figure*}

Consider two alternative scripts for the same story. A direct comparison would execute each script and wait for both videos. ReelBranch uses the saved state in two ways. It identifies previously executed alternatives whose outcomes can inform the comparison, and it provides a starting point for executing the new scripts. Only the first use is needed to estimate the current rewards. Sections~\ref{sec:build}--\ref{sec:siblings} describe how we collect, retrieve, and compare these outcomes. Figure~\ref{fig:overview} and Algorithm~\ref{alg:reelbranch} show how execution continues alongside learning.

\subsection{Semantic clustering and budgeted tree pruning}
\label{sec:build}

The execution budget determines which checkpoints are available for local learning. CacheTree allocates further branching across representative paths rather than expanding every candidate. Each tree edge executes a proposed argument action and any intervening passthrough tools, ending at the next branchable decision or at termination. Branchable decisions include narrative, scene-script, reference, image, and video operations; Appendix~\ref{app:tree} lists the tools.

\paragraph{Clustering with historical context.}
For each continuing candidate $i$, let $t_i$ denote the executed tool, $P_i$ the preceding semantic stages, and $D_i$ the current-stage content. Fixed projectors extract keyed content such as the narrative, characters, and individual scenes, which we encode with BGE-M3~\citep{chen2024m3}. We compare aligned content within the current stage to obtain $S_{\mathrm{stage}}$. For $S_{\mathrm{pre}}$, we remove the exactly shared entry prefix and take the minimum similarity across the remaining aligned historical stages. This check prevents similar current outputs from grouping paths with different upstream decisions. Appendix~\ref{app:tree} defines the projections and similarity functions.

We cluster candidates that executed the same tool in two steps. Greedy complete-link clustering first forms prefix clusters $C_{\mathrm{pre}}$ and then forms stage clusters $C\subseteq C_{\mathrm{pre}}$. A candidate joins a cluster only when both conditions hold:
\begin{equation}
\begin{aligned}
\min_{j\in C_{\mathrm{pre}}}S_{\mathrm{pre}}(i,j)&\geq\tau_{\mathrm{pre}},\\
\min_{j\in C}S_{\mathrm{stage}}(i,j)&\geq\tau_{\mathrm{stage}}.
\end{aligned}
\label{eq:cluster_admission}
\end{equation}

Requiring agreement with every member prevents a chain of pairwise similarities from joining otherwise incompatible paths.

\paragraph{Pruning by proposal mass.}
We assign each candidate a mass based on how often its action was proposed. If parent $r$ has incoming mass $\omega_r$ and proposes action $a$ a total of $n_{r,a}$ times, the candidate mass $m_i$, normalized frontier mass $q_i$, and cluster mass $M_C$ are
\begin{equation}
\begin{gathered}
m_i=\omega_r\frac{n_{r,a}}{\sum_b n_{r,b}},\qquad
q_i=\frac{m_i}{\sum_{j\in F_\ell}m_j},\\
M_C=\sum_{i\in C}q_i.
\end{gathered}
\label{eq:frontier_mass}
\end{equation}

Here $F_\ell$ is the continuing frontier. Failed and terminal proposals count in the parent denominator but do not enter $F_\ell$. Thus, mass measures proposal frequency rather than video quality, and it is not used as a training weight. We sort the $L_C$ clusters by decreasing $M_C$ and retain the first $J$:
\begin{equation}
\begin{gathered}
j_\rho=\min\left\{j\in\{1,\ldots,L_C\}:
\sum_{h=1}^{j}M_{C_h}\geq\rho\right\},\\
J=\min\{j_\rho,B_f\}.
\end{gathered}
\label{eq:frontier_pruning}
\end{equation}

This rule seeks to cover a fraction $\rho\in(0,1]$ of proposal mass with at most $B_f\geq1$ clusters. When the cap binds, coverage may fall below $\rho$. Paths outside these clusters stop branching, but their executed segments remain available.

Within each retained cluster, we select a weighted medoid as the checkpoint for further expansion. Letting $S_{\mathrm{rep}}=(S_{\mathrm{pre}}+S_{\mathrm{stage}})/2$ and setting self-similarity to one, we obtain
\begin{equation}
\begin{gathered}
i_C^\star\in\arg\max_{i\in C}
\frac{\sum_{j\in C}q_jS_{\mathrm{rep}}(i,j)}{M_C},\\
\mathcal R_{\ell+1}=\{c_{i_C^\star}:C\in\{C_1,\ldots,C_J\}\}.
\end{gathered}
\label{eq:representative}
\end{equation}

The representative is an existing checkpoint, so it retains its own artifacts and execution state while inheriting the cluster mass. Clustering changes where the budget is spent without merging execution states. Appendix~\ref{app:theory_tree} bounds the resulting frontier approximation under value regularity, separating representative distortion from discarded mass. When the proposal budget allows multiple batches, an optional diversity-gain rule can stop further proposals; Appendix~\ref{app:tree} gives the rule and its defaults.

\paragraph{Terminal evidence and training sources.}
We resume eligible unfinished actions from their saved endpoints and complete them under $\mu$ without further branching. Their evaluated terminal outcomes populate the bank; a completed video enters the scored bank only after evaluation. Pruned paths may also receive one terminal continuation. Training checkpoints are selected separately through a validated manifest of successful source-action records, which defines $\mathcal C$ and $d_{\mathcal C}$. They need not belong to the final frontier or already have completed videos. Appendix~\ref{app:sources} details terminal completion and source selection.

\subsection{Outcome-bank feedback and background execution}
\label{sec:reuse}
\label{sec:collection}

For each proposed action we ask two questions. What can previously scored continuations tell us about this action now? Does the action still require execution? Similar arguments can inform the first answer. Only a compatible exact match permits us to reuse an execution.

\paragraph{Source admission and the frozen bank.}
Training draws checkpoints from the validated manifest described in Appendix~\ref{app:sources}; the recorded admission settings appear in Appendix~\ref{app:manifest}. At the first valid rubrics request for a sibling group, we freeze the eligible candidates and available leaf scores as $\mathcal B_g$. Candidates are associated with the same source checkpoint $c$ and pending tool $u(c)$. Every sibling reranks this shared pool for its own proposed arguments. The snapshot remains fixed even when background scores arrive. Source admission, retrieval count, and score availability are distinct stages: $K$ counts sampled siblings, whereas $K_{\mathrm{ret}}$ is the maximum number of candidates retrieved for one action.

\paragraph{Retrieve alternatives, then select scored observations.}
For query action $a$, an argument reranker assigns scores $\sigma_j(c,a)\in[0,1]$ and selects the first $K_{\mathrm{ret}}$ candidates in descending score order, with identifier-based ties. The reported setting is $K_{\mathrm{ret}}=3$. For scored leaf $\ell$ with trajectory $\tau_\ell$, write $q_\ell=r_{\mathrm{term}}(x,\tau_\ell)\in[0,1]$ for its observed rubrics score under that context. The leaf score excludes format validity; the retrieved estimate below supplies the rubrics term of the training reward. Candidate $j$ contributes only if it has distinct terminal leaves with complete, compatible rubrics scores. Let $\mathcal L_{g,j}$ be this scored subset. We compute
\begin{equation}
\bar q_{g,j}=\frac{1}{|\mathcal L_{g,j}|}\sum_{\ell\in\mathcal L_{g,j}}q_\ell,
\qquad |\mathcal L_{g,j}|>0.
\label{eq:cache_subtree_mean}
\end{equation}
Appendix~\ref{app:manifest} specifies score compatibility. Genuine zero scores remain observations. Candidates without usable scores are removed without retrieving replacements. Let $\mathcal I_g(c,a)$ contain the remaining candidates. Their rubrics estimate is
\begin{equation}
\begin{gathered}
\widehat q_g(c,a)=
\frac{\sum_{j\in\mathcal I_g(c,a)}\sigma_j(c,a)\bar q_{g,j}}
{\sum_{j\in\mathcal I_g(c,a)}\sigma_j(c,a)},\\
\sum_{j\in\mathcal I_g(c,a)}\sigma_j(c,a)>0.
\end{gathered}
\label{eq:cache_performance}
\end{equation}
Averaging within each subtree first prevents its leaf count from automatically determining its retrieval weight. A zero weight denominator makes the estimate unavailable. The argument reranker operates before the new action executes; it is distinct from the semantic-stage encoder used for tree construction. Appendix~\ref{app:retrieval} specifies projections, truncation, and exact projected matches.

\paragraph{Training feedback and availability.}
For an action with available feedback, the training reward is
\begin{equation}
R_g=0.2\,r_{\mathrm{format}}+0.8\,r_{\mathrm{rubrics},g}.
\label{eq:training_reward}
\end{equation}
Here $r_{\mathrm{format}}$ is binary tool-name and argument-format validity. For a valid branch action, $r_{\mathrm{rubrics},g}=\widehat q_g(c,a)$ denotes its complete outcome-quality estimate; its scoring configuration is fixed within the group. A malformed branch action has both terms set to zero and receives an available zero reward. A valid branch action without a usable rubrics estimate has availability zero and is excluded from the group statistics and reward-driven update; passing the format check alone does not provide a replacement reward. Missing observations are not imputed as zero. Nonbranch records follow their separate validation rule, while this dataset targets branch decisions. Section~\ref{sec:siblings} turns available rewards into local advantages; Appendix~\ref{app:reward_details} documents availability and execution handling. Historical analyses retain their original rubrics configurations.

\paragraph{Background execution and future evidence.}
Each valid action requiring rubrics evaluation also issues an execution request. A compatible exact hit reuses completed work; a miss submits or reattaches a continuation under $\mu$, even when the current proxy reward is already available. Semantic similarity estimates feedback but does not authorize execution reuse. Exact candidates use the same weighted reward calculation as other retrieved candidates. New terminal scores enter future snapshots, leaving the current group's rewards unchanged. This allows local training to precede completion of its new videos, while those background executions still incur cost. Appendix~\ref{app:reward_details} describes the execution contract and availability cases.

\paragraph{Connection to the analysis.}
The snapshot fixes what the siblings can retrieve. Their queries still select and weight different candidates, so errors can differ across siblings. Appendix~\ref{app:theory_reward} accounts for bias and covariance among reused outcomes. We next examine which errors affect the update.

\subsection{Checkpoint-local credit assignment}
\label{sec:siblings}

At checkpoint $c$, we sample $K\geq2$ sibling arguments for its pending tool using one behavior-policy version $v_b$:
\begin{equation}
a^{(k)}\sim\pi_{v_b}(\cdot\mid s(c),u(c)),\qquad k=1,\ldots,K.
\label{eq:sampling}
\end{equation}

These sibling actions share the history, artifacts, tool state, and outcome-bank snapshot $\mathcal B_g$. For example, at a scene-script checkpoint, they propose different scripts for the same story and assets. Fixing this context isolates the action being compared from changes to the preceding workflow.

We obtain each sibling reward $R_{g,k}$ using the estimator defined in Section~\ref{sec:reuse}.
 Let $z_{g,k}$ indicate whether a reward is available, $\mathcal V_g=\{k:z_{g,k}=1\}$ be the available siblings, and $n_g=|\mathcal V_g|$. For $n_g\geq2$, we compute relative advantages as
\begin{equation}
\begin{gathered}
\bar R_g=\frac{1}{n_g}\sum_{j\in\mathcal V_g}R_{g,j},\\
\widehat A^{(k)}=\frac{R_{g,k}-\bar R_g}{d_g},\quad k\in\mathcal V_g.
\end{gathered}
\label{eq:advantage}
\end{equation}

Here $d_g$ is one for centering alone. The main run uses the sample standard deviation plus $\epsilon$. Only generated argument tokens receive the advantage. Unavailable actions are masked. Empty groups yield no update, and a singleton uses an uncentered reward (Appendix~\ref{app:credit}).

\paragraph{Which errors matter?}
Fix the same $n_g\geq2$ available actions. Let $R_k^\star$ denote the target reward under the scoring rule in Section~\ref{sec:reuse}, using $Q^\mu$ for the rubrics term of a valid action and zero reward for a malformed action. Write $e_k=R_{g,k}-R_k^\star$ and let bars denote group means. The error in a centered reward is
\[
(R_{g,k}-\bar R_g)-(R_k^\star-\bar R^\star)
=e_k-\bar e_g.
\]
A common additive error cancels and leaves the sample standard deviation unchanged. The shift must apply to every included reward. If a malformed action retains its zero, a shift in the scores of valid actions alone can change the comparison. With $\Delta_e=\max_k e_k-\min_k e_k$, any target gap larger than $\Delta_e$ retains its sign. A common snapshot can still yield different errors because the actions can weight its observations differently. Appendix~\ref{app:theory_advantage} relates these differences to the weights on shared observations and bounds the change in standardized advantages.

\begin{table*}[t]
\centering
\caption{Video-quality evaluation scores (0--100; higher is better), grouped by public weight availability. Bold marks the highest score per column; green gains are absolute points over the starting Qwen3.8-27B actor. The VBench columns use six-dimensional aggregates (6D), defined in Section~\ref{sec:video_quality}.}
\label{tab:main}
\small
\setlength{\tabcolsep}{7pt}\renewcommand{\arraystretch}{1.08}\begin{tabular*}{0.84\textwidth}{@{\extracolsep{\fill}}cccc@{}}
\toprule
Model & \shortstack{VBench\\(6D)} & \shortstack{ViMax-Bench\\Score} & \shortstack{VBench-Long\\(6D)}\\
\midrule
\multicolumn{4}{c}{\textit{Closed-source models}}\\\addlinespace[2pt] GPT-5.5 & 74.39 & 90.72 & 77.51\\
GPT-6 Astra & 77.17 & 94.69 & 78.01\\
\midrule\multicolumn{4}{c}{\textit{Open-weight models}}\\\addlinespace[2pt] Qwen3.8-27B & 73.69 & 90.03 & 76.98\\
Qwen3.5-122B-A10B & 77.03 & 89.98 & 76.45\\
DeepSeek-V4.1-Flash & 76.03 & 90.63 & 78.16\\
Kimi-K2.6 & 77.05 & 91.15 & 77.62\\
Kimi-K3 & 76.85 & 93.19 & 78.39\\
Qwen3.8-Flash-Next & 76.32 & 93.18 & 77.83\\
\midrule
\multicolumn{4}{c}{\textit{Ours}}\\\addlinespace[2pt] \textbf{ReelBranch RL} & \textbf{78.33} & \textbf{95.31} & \textbf{81.06}\\\addlinespace[1pt] \textit{Gain over original model} & \textcolor{ctgreen}{\textbf{+4.64}} & \textcolor{ctgreen}{\textbf{+5.28}} & \textcolor{ctgreen}{\textbf{+4.08}}\\

\bottomrule
\end{tabular*}
\end{table*}

\begin{algorithm}[t]
\caption{\method{}: core learning loop}
\label{alg:reelbranch}
\small
\begin{algorithmic}[1]
\Require Task roots; builder; actor $\pi_\theta$; fixed continuation $\mu$; evaluator; execution and training budgets
\State Build the execution tree: cluster paths, prune by mass, and expand medoid checkpoints
\State Select validated training sources $(\mathcal C,d_{\mathcal C})$ and initialize the outcome bank
\State Start background completion and evaluation of eligible unfinished branches
\While{training budget remains}
    \State Sample sibling actions at $c\sim d_{\mathcal C}$ from one behavior-policy version
    \State Estimate sibling rewards using a fixed bank snapshot; mark unavailable rewards
    \State Reuse compatible exact executions; complete misses in the background for future groups
    \State Use AsyncFlow to process ready groups, compute advantages, and update action tokens
\EndWhile
\State Stop collection and finalize accepted work under the stopping rules in Appendix~\ref{app:algorithm}
\end{algorithmic}
\end{algorithm}

Tree construction creates execution segments, terminal continuations provide observed scores, and local training compares newly sampled actions. Appendix~\ref{app:algorithm} gives the detailed procedures, including budget limits, unavailable feedback, and recovery of unfinished work.

\section{Asynchronous Implementation}
\label{sec:async}\label{sec:async_pipeline}\label{sec:async_lifecycle}\label{sec:async_weights}
AsyncFlow runs rollout, actor-forward, reference-forward, and optimization in separate pools. A group is ready once its reward availability and forward probabilities are known. An unavailable reward masks its action; a pending probability computation keeps the group waiting. The trainer accepts records from behavior version $b$ when $0\leq v-b\leq S$ at trainer version $v$~\citep{fu2025areal}. Each accepted group keeps its original siblings and bank snapshot even if new videos finish during training.

\paragraph{Update and scheduling.}\label{sec:correction}\label{sec:async_balance}
The actor-forward pass recomputes token probabilities at the behavior checkpoint. We filter the training-engine to rollout-engine probability ratio~\citep{ling2025every}, cap the current-policy to behavior-policy ratio, and hold their product fixed within an optimizer step. Dual-clipped PPO and a frozen-reference KL term update available action tokens. Within each compute stage, a scheduler balances estimated token work across ranks with equal record counts. Appendices~\ref{app:async_details} and~\ref{app:loss} give the execution rules and token objective.

\section{Evaluation and Mechanism Analysis}
\label{sec:experiments}

We evaluate the trained actor on complete workflows and then examine the decisions that supply its training signal. ReelBranch RL starts from Qwen3.8-27B and samples $K=5$ siblings per checkpoint (Appendix~\ref{app:manifest}). We use separate records to study feedback, execution overlap, and cross-shot dependencies (Appendix~\ref{app:evaluation}).

\begin{figure*}[t]
\centering
\definecolor{gapmark}{HTML}{C65D12}
\definecolor{holdmark}{HTML}{00866D}
\resizebox{\textwidth}{!}{%
\begin{tikzpicture}[x=1bp,y=1bp]
\path[use as bounding box] (0,0) rectangle (432,396);
\node[anchor=south west,inner sep=0] at (0,0)
 {\includegraphics[viewport=0 29 432 249,clip,width=432bp]{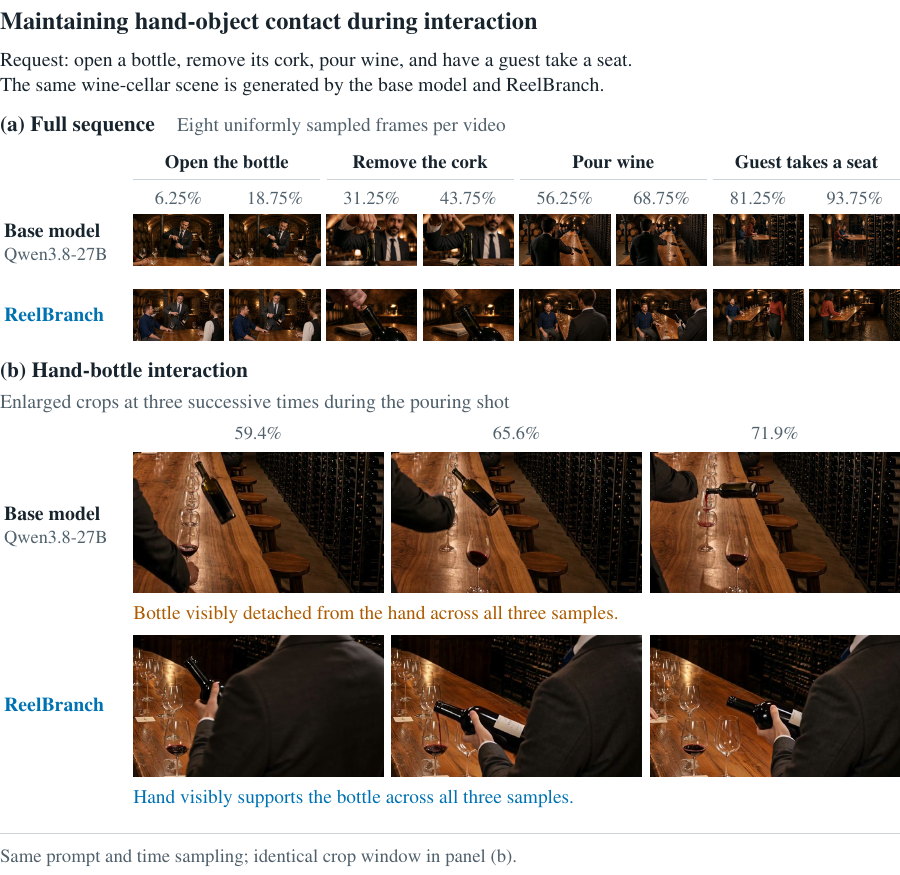}};
\node[anchor=west,font=\fontsize{10.3}{12}\selectfont,inner sep=0] at (0,389.5) {(a) Four-stage overview};
\node[font=\fontsize{8.5}{10}\selectfont,inner sep=0] at (101.875,369.5) {Open the bottle};
\node[font=\fontsize{8.2}{9.5}\selectfont\itshape,text=black!65,inner sep=0] at (101.875,355.5) {18.75\%};
\node[anchor=south west,inner sep=0] at (56.000,295) {\includegraphics[viewport=110.37500 292.60156 153.75000 317.00000,clip,width=91.75bp]{figures/reelbranch_showcase_wine_contact.pdf}};
\node[anchor=south west,inner sep=0] at (56.000,232) {\includegraphics[viewport=110.37500 256.60156 153.75000 281.00000,clip,width=91.75bp]{figures/reelbranch_showcase_wine_contact.pdf}};
\node[font=\fontsize{8.5}{10}\selectfont,inner sep=0] at (196.625,369.5) {Remove the cork};
\node[font=\fontsize{8.2}{9.5}\selectfont\itshape,text=black!65,inner sep=0] at (196.625,355.5) {43.75\%};
\node[anchor=south west,inner sep=0] at (150.750,295) {\includegraphics[viewport=203.12500 292.60156 246.50000 317.00000,clip,width=91.75bp]{figures/reelbranch_showcase_wine_contact.pdf}};
\node[anchor=south west,inner sep=0] at (150.750,232) {\includegraphics[viewport=203.12500 256.60156 246.50000 281.00000,clip,width=91.75bp]{figures/reelbranch_showcase_wine_contact.pdf}};
\node[font=\fontsize{8.5}{10}\selectfont,inner sep=0] at (291.375,369.5) {Pour wine};
\node[font=\fontsize{8.2}{9.5}\selectfont\itshape,text=black!65,inner sep=0] at (291.375,355.5) {68.75\%};
\node[anchor=south west,inner sep=0] at (245.500,295) {\includegraphics[viewport=295.87500 292.60156 339.25000 317.00000,clip,width=91.75bp]{figures/reelbranch_showcase_wine_contact.pdf}};
\node[anchor=south west,inner sep=0] at (245.500,232) {\includegraphics[viewport=295.87500 256.60156 339.25000 281.00000,clip,width=91.75bp]{figures/reelbranch_showcase_wine_contact.pdf}};
\node[font=\fontsize{8.5}{10}\selectfont,inner sep=0] at (386.125,369.5) {Guest takes a seat};
\node[font=\fontsize{8.2}{9.5}\selectfont\itshape,text=black!65,inner sep=0] at (386.125,355.5) {93.75\%};
\node[anchor=south west,inner sep=0] at (340.250,295) {\includegraphics[viewport=388.62500 292.60156 432.00000 317.00000,clip,width=91.75bp]{figures/reelbranch_showcase_wine_contact.pdf}};
\node[anchor=south west,inner sep=0] at (340.250,232) {\includegraphics[viewport=388.62500 256.60156 432.00000 281.00000,clip,width=91.75bp]{figures/reelbranch_showcase_wine_contact.pdf}};
\node[anchor=west,align=left,font=\fontsize{8}{9.5}\selectfont,inner sep=0] at (1,320.8) {Starting actor\\Qwen3.8-27B};
\node[anchor=west,font=\fontsize{8}{9.5}\selectfont\bfseries,text=holdmark,inner sep=0] at (1,257.8) {ReelBranch RL};
\fill[white] (0,106.5) rectangle (62.6,174);
\node[anchor=west,align=left,font=\fontsize{8}{9.5}\selectfont,inner sep=0] at (1,140.25) {Starting actor\\Qwen3.8-27B};
\fill[white] (0,18.5) rectangle (62.6,86);
\node[anchor=west,font=\fontsize{8}{9.5}\selectfont\bfseries,text=holdmark,inner sep=0] at (1,52.25) {ReelBranch RL};
\fill[white] (63.5,177) rectangle (432,188);
\foreach \xx/\tt in {124/59.375,248/65.625,372/71.875}{
 \node[font=\fontsize{8.2}{9.5}\selectfont\itshape,text=black!65,inner sep=0] at (\xx,183.5) {\tt\%};
}
\draw[white,line width=2.1bp] (88.375,110.250) rectangle (117.438,171.188);
\draw[gapmark,line width=1.6bp] (88.375,110.250) rectangle (117.438,171.188);
\draw[white,line width=2.1bp] (210.500,134.625) rectangle (243.312,168.375);
\draw[gapmark,line width=1.6bp] (210.500,134.625) rectangle (243.312,168.375);
\draw[white,line width=2.1bp] (327.938,146.812) rectangle (366.375,161.812);
\draw[gapmark,line width=1.6bp] (327.938,146.812) rectangle (366.375,161.812);
\draw[white,line width=2.1bp] (93.062,44.750) rectangle (109.000,67.250);
\draw[holdmark,line width=1.6bp] (93.062,44.750) rectangle (109.000,67.250);
\draw[white,line width=2.1bp] (219.875,31.625) rectangle (241.438,54.125);
\draw[holdmark,line width=1.6bp] (219.875,31.625) rectangle (241.438,54.125);
\draw[white,line width=2.1bp] (360.750,32.562) rectangle (380.438,56.000);
\draw[holdmark,line width=1.6bp] (360.750,32.562) rectangle (380.438,56.000);
\fill[white] (63.5,88) rectangle (432,104.5);
\node[anchor=west,font=\fontsize{8}{9.5}\selectfont\bfseries,text=gapmark,inner sep=0] at (64,95.5)
 {Hand--bottle separation at all three sampled instants.};
\fill[white] (63.5,0) rectangle (432,16);
\node[anchor=west,font=\fontsize{8}{9.5}\selectfont\bfseries,text=holdmark,inner sep=0] at (64,8)
 {Visible hand support at all three sampled instants.};
\end{tikzpicture}%
}
\caption{Wine-tasting request: open a bottle, remove the cork, pour wine, and seat a guest. (a) Four full-view samples; the complete eight-frame sequence is in Appendix~\ref{app:showcases}. (b) Three successive pouring-shot samples with an identical crop window for both models. Orange marks hand--bottle separation; green marks visible hand support. Percentages denote relative video time. Frames are only cropped and resized.}
\label{fig:showcase-wine-contact}
\end{figure*}

\subsection{How do the completed videos compare?}
\label{sec:video_quality}

Table~\ref{tab:main} compares nine configurations. We use the official VBench~\citep{huang2024vbench} and VBench-Long~\citep{huang2025vbenchpp} implementations to score subject consistency, background consistency, motion smoothness, dynamic degree, aesthetic quality, and imaging quality. VBench (6D) averages these six dimensions. VBench-Long (6D) gives equal weight to their means on our VBench subset and our 80-request ViMax-Bench set. Both aggregates are specific to this study. The ViMax-Bench column reports our video judge's score on the local set, which differs from the original evaluation protocol~\citep{huang2026vimax}.

ReelBranch RL ranks first on all three measures. Relative to Qwen3.8-27B, it gains 4.64 points on VBench (6D), 5.28 on ViMax-Bench, and 4.08 on VBench-Long (6D). The corresponding differences from GPT-6 Astra are 1.16, 0.62, and 3.05 points. These are configuration-level differences on two task sets. All nine configurations completed the generation requests. The summaries do not identify the evaluated RL checkpoint, provide valid-score counts for each model, or confirm a common evaluator version and disjoint training and evaluation tasks (Appendix~\ref{app:additional_backbones}).

\paragraph{Qualitative example: hand--object interaction.}
The wine-tasting request in Figure~\ref{fig:showcase-wine-contact} calls for opening a bottle, removing the cork, pouring wine, and seating a guest. We examine the pouring shot at three successive instants using the same crop for both models. In all three samples from the starting actor, a gap separates the hand from the bottle. In the corresponding ReelBranch RL frames the hand supports the bottle. The full views show where the interaction occurs in the requested sequence (Appendix~\ref{app:showcases}). This example illustrates a difference in physical contact that the aggregate scores alone cannot localize to a particular shot.

\subsection{When does retrieval distinguish actions?}
\label{sec:feedback_cases}
\label{sec:offline_mechanisms}
\label{sec:hyperparameter_sensitivity}

\begin{table}[!ht]
\centering
\caption{Fixed-bank feedback analysis on separate historical cohorts: (a) semantic weighting and (b) retrieval count.}
\label{tab:offline_ablation}
\small
\setlength{\tabcolsep}{4pt}
\renewcommand{\arraystretch}{1.06}
\begin{tabular*}{\columnwidth}{@{\extracolsep{\fill}}ccc@{}}
\toprule
\multicolumn{3}{c}{\textit{(a) Semantic weighting: 3,710 groups}}\\
\midrule
Weighting & \shortstack{Distinguishable\\groups} & Rate (\%)\\
\midrule
Uniform & 1,041 & 28.06\\
Semantic & \textbf{1,780} & \textbf{47.98}\\
\midrule
\multicolumn{3}{c}{\textit{(b) Retrieval count: 305 actions}}\\
\midrule
$K_{\mathrm{ret}}$ & Available (\%) & $\overline{|\Delta R|}$\\
\midrule
1 & 97.70 & 0.02087\\
2 & 99.34 & 0.00932\\
3 (reference) & 100.00 & 0.00000\\
5 & 100.00 & 0.00367\\
\bottomrule
\end{tabular*}
\par\smallskip
\begin{minipage}{\columnwidth}\footnotesize
(a) Spread $\geq10^{-4}$ in historical $\widehat q$. (b) $\Delta R=R_K-R_3$; reward changes use paired available actions.
\end{minipage}
\end{table}

\paragraph{Source of action differences.}
Consider two actions $a,b$ with available estimates. Let $z$ collect the means of their retained scored candidates. Extend the normalized weights by zero to the union of these candidates. Then
\begin{equation}
\widehat q_g(c,a)-\widehat q_g(c,b)
=\bigl(w(a)-w(b)\bigr)^\top z.
\label{eq:feedback_difference}
\end{equation}
Only weight differences aligned with differences in candidate means separate the actions. A common shift cancels because both weight vectors sum to one (Appendix~\ref{app:feedback_mechanism}). What does a tie imply about action quality?

Identical weights eliminate noise from the predicted gap but also force a tie even if one action is better. Equation~\ref{eq:relative_mse} in Appendix~\ref{app:theory_advantage} separates the bias and variance of this comparison for valid scored siblings. The following analysis isolates the effect of the weights on predicted gaps.

\paragraph{Weighting the same evidence.}
In 3,710 historical groups of five actions, we held the retrieved candidates fixed for each action and changed only their weights. At a spread threshold of $10^{-4}$, semantic weighting raised the share of distinguishable groups from 28.06\% to 47.98\%, a gain of 19.92 percentage points, or 739 additional groups (Table~\ref{tab:offline_ablation}a). These records used an earlier rubrics configuration.

\paragraph{Why differences arise.}
Five actions retrieved the same two scored candidates. Uniform weights gave identical estimates, while semantic weights produced a spread of 0.004294 (Appendix~\ref{app:offline_mechanisms}). In a reference-selection group, only one common scored candidate survived filtering. All five actions assigned it unit weight and tied (Appendix~\ref{app:feedback_cases}).

\paragraph{Retrieval depth.}
All 305 actions in a separate sample of 64 groups selected by hash had feedback at $K_{\mathrm{ret}}=3$. Reducing the count to one or two left seven or two actions without feedback, respectively. Only 95 actions had more than three candidates. Of these, 29 had a tie between ranks three and four, resolved by candidate identifier (Table~\ref{tab:offline_ablation}b, Appendix~\ref{app:hyperparameter_sensitivity}).

\paragraph{What does separation establish?}
Table~\ref{tab:offline_ablation}a measures differences in predictions. Section~\ref{sec:siblings} bounds the effect of differences in prediction \emph{errors}. Testing whether the predicted ordering holds for new videos requires independent continuations (Appendix~\ref{app:evaluation}).

\subsection{When is a group ready for training?}
\label{sec:execution_evidence}

In one four-shot workflow, the agent proposed the story 41.53 minutes before the final video was returned. Across 26 branch decisions, the median interval was 34.12 minutes. For 15 of 26 decisions (57.7\%), the interval exceeded 30 minutes (Table~\ref{tab:horizon_audit}b).

ReelBranch can use bank feedback while the video is still in production. Let $L$ and $T_{\mathrm{RB}}$ denote the times from proposal to video return and group readiness, respectively. If $T_{\mathrm{RB}}<L$, requiring a score on the returned video would delay readiness by at least $L-T_{\mathrm{RB}}$ (Appendix~\ref{app:readiness}). The trace measures only $L$.

In a separate run spanning 146 updates in 69.62 hours, scored groups arrived during 261 of 292 training calls. Actor and reference forward passes overlapped for 7.25 hours (57.4\% of actor-forward time). Measuring speedup requires a matched synchronous run (Appendix~\ref{app:runtime_observations}).

\subsection{How far can one decision propagate?}
\label{sec:workflow_length}

In the audited workflow, each transition used the preceding shot's first frame to generate an anchor for the next shot. Asset and task identifiers link eight generation decisions across all four shots (Appendix~\ref{app:horizon_dependencies}). Restoring a checkpoint holds these earlier assets fixed when comparing new proposals.

\section{Related Work}
\label{sec:related}

Scene and workflow planners coordinate long video generation~\citep{lin2024videodirectorgpt,wu2025movieagent}. Recent methods train script generation, routing, or multistep planning~\citep{mu2026script,li2026frameworkers,feng2026newton}, and VideoWeaver refines reusable skills from execution feedback~\citep{wei2026videoweaver}. AgenticGen applies DPO followed by GRPO to strategy selection and draft generation for advertising videos~\citep{bu2026agenticgen}. VideoGen-Agent trains a shared multitask tool-use policy through supervised fine-tuning and trajectory-level agentic RL~\citep{li2026videogenagent}. MVAgent uses Trunk-GDPO to compare newly rendered shot candidates, continue the best candidate, and overlap rendering with asynchronous updates~\citep{kong2026mvagent}. ReelBranch instead learns pending-tool arguments from a frozen bank of previously scored terminal continuations, without waiting for each proposed action to render before its update.

Process and continuation supervision provide finer-grained feedback for reasoning~\citep{lightman2024verify,wang2024mathshepherd,kazemnejad2025vineppo}. Tree methods compare branches, group recurring states, or allocate rollout budgets by informativeness~\citep{hou2025treerl,ji2025treesearch,zong2026at2po,feng2025gigpo,hu2026infotree,he2026bpo}. BranPO compares sampled suffixes and RTPO fixes downstream policies during turn-wise updates~\citep{zhao2026branpo,li2026rtpo}. Our estimator instead uses a fixed bank of previously scored leaves for a newly sampled action.

Execution systems reuse token prefixes, tool histories, or restorable environment states~\citep{zheng2024sglang,kumar2026tvcache,dong2026deltabox,wu2026crab}. HybridFlow provides a distributed RLHF dataflow framework~\citep{sheng2025hybridflow}. Asynchronous RL separates collection and learning~\citep{espeholt2018impala,fu2025areal}, with different treatments of group waiting and routing bias~\citep{hou2026sao,xu2026tailsieve}. ReelBranch retains each sibling group and its bank snapshot while media generation proceeds.

\section{Conclusion}
ReelBranch enables a video agent to learn from individual tool calls before the resulting videos are complete. Two scripts proposed at the same checkpoint can draw on the same scored continuations in CacheTree. For each proposal, the agent gives more weight to outcomes from similar scripts. AsyncFlow overlaps policy updates with rollouts that inform later comparisons. We show that the estimated rewards preserve the order of two actions if the target reward gap exceeds the absolute difference between their estimation errors. ReelBranch RL ranks first among nine configurations on all three video quality metrics, with gains of 4.08 to 5.28 points over Qwen3.8-27B.

\clearpage

{\small
\bibliographystyle{ieeenat_fullname}
\bibliography{cachetree_refs}
}

\clearpage
\onecolumn
\appendix
\setcounter{table}{0}
\setcounter{figure}{0}
\setcounter{equation}{0}
\setcounter{algorithm}{0}
\renewcommand{\thetable}{S\arabic{table}}
\renewcommand{\thefigure}{S\arabic{figure}}
\renewcommand{\theequation}{S\arabic{equation}}
\renewcommand{\thealgorithm}{S\arabic{algorithm}}
\renewcommand{\theHtable}{appendix.\arabic{table}}
\renewcommand{\theHfigure}{appendix.\arabic{figure}}
\renewcommand{\theHequation}{appendix.\arabic{equation}}
\renewcommand{\theHalgorithm}{appendix.\arabic{algorithm}}
\begin{center}
{\Large\bfseries Appendices\par}
\end{center}
\medskip
\section{Execution and Collection Protocol}
\label{app:protocol}

\paragraph{Video workflows and recoverable states.}
A task $x$ consists of a creative brief, input assets, and output constraints. At step $t$, an agent observes $s_t$, issues a tool action $a_t$, and receives observations and updated artifacts. A trajectory is $\tau=(s_0,a_0,\ldots,s_T)$, following the reasoning-and-acting interface of language agents~\citep{yao2023react}. Here, transitions include media-generation tools and asynchronous jobs. The realized horizon counts new argument decisions at the six branchable tool classes, with the counting rule and exclusions specified in Appendix~\ref{app:horizon_definition}.

We distinguish the visible state $s(c)$ from a recoverable checkpoint $c$. The latter includes the history, artifact references, tool state, pending call, and lineage needed to resume execution. State restoration must preserve these dependencies. Checkpoint/rollback systems such as DeltaBox address stateful agent execution~\citep{dong2026deltabox}; remote media services additionally require durable artifact and job semantics. Restoring a text prefix alone cannot establish equivalence of such executions.

\paragraph{Local actions and continuation.}
At a checkpoint, the trainable policy selects arguments for the fixed pending tool $u(c)$. Eligible stages include narrative construction, scene scripting, reference selection, image prompting, and video-generation configuration. Status queries and bookkeeping proceed without new branching layers. Tool selection itself is outside this parameter-only training objective. Table~\ref{tab:decision_tools} specifies the branching boundary: six tool classes admit alternative arguments, while camera-tree validation contributes historical context without opening a new branch.

When a proposed action requires new execution, an online continuation agent $\mu$ completes the workflow from that decision. The submitted model identifier, prompt, explicit decoding options, and tool interface remain unchanged within a collection context; unspecified options use service defaults (Appendix~\ref{app:manifest}). This agent is distinct from both the evolving actor and the frozen reference policy used for KL regularization. The analysis assumes a fixed $\mu$, specifying a common downstream policy while allowing stochastic tool outputs and continuations. The cache-based training protocol can estimate an action's performance before its own continuation finishes.

We distinguish three units of work. A \emph{construction segment} executes one branch action and any intervening passthrough tools, stopping before the next branchable tool or at termination. A \emph{terminal continuation} follows the remaining workflow to a terminal outcome and may contain many tool calls. A \emph{local training record} contains one sampled argument action at one checkpoint; only that action's tokens receive policy gradients. Thus, local training changes one decision even when obtaining its downstream evidence requires a long continuation. The builder proposes construction alternatives, the actor produces training actions, and $\mu$ completes evaluation continuations; the frozen KL reference supplies a regularizer.

\paragraph{Observed terminal feedback.}
Let $r_{\mathrm{term}}(x,\tau)$ denote the complete observed rubrics score for a terminal trajectory under the context-specific evaluator:
\begin{equation}
r_{\mathrm{term}}(x,\tau)=\operatorname{Eval}(x,\tau)\in[0,1].
\label{eq:reward}
\end{equation}
For leaf $\ell$, $q_\ell=r_{\mathrm{term}}(x,\tau_\ell)$ is the stored observation. Subtree means $\bar q_{g,j}$ and the retrieved estimate $\widehat q_g(c,a)$ aggregate these observations; for a valid action with available feedback, $r_{\mathrm{rubrics},g}=\widehat q_g(c,a)$ enters Equation~\ref{eq:training_reward}. Format validity is checked separately and is not part of $q_\ell$. Appendix~\ref{app:manifest} specifies the evaluator interface and available configuration information. An absent evaluation has no observed score and is not equivalent to a scored failure. Environment cost is measured separately, including generation calls, evaluator calls, and failed attempts.
\paragraph{Collection context.}
A context identifies the checkpoint collection and sampler, continuation configuration, evaluator, and reward-estimation settings. Each sibling group additionally binds one behavior-policy version and an immutable snapshot of its candidate outcome bank. The builder's proposal policy and the schedules for tree refresh and score backfill are explicit run inputs. Changes create new contexts or future bank snapshots; outstanding groups retain their original provenance.

\section{Checkpoint Construction Details}
\label{app:tree}

\subsection{Branching tools and semantic representations}
\begin{table}[t]\centering
\caption{Decision boundaries in the video workflow. Branching varies the arguments of the indicated tool. Camera-tree validation affects later historical comparisons but has no sibling proposals of its own.}
\label{tab:decision_tools}
\small
\begin{tabularx}{\linewidth}{>{\centering\arraybackslash}p{2.9cm}Y >{\centering\arraybackslash}p{2.1cm}}
\toprule
Tool class & Decision content & Role\\
\midrule
Story validation & Narrative, visual style, characters, continuity rules & Branch action\\
Scene-script validation & Scene decomposition and complete scene descriptions & Branch action\\
Reference selection & Target frame and selected reference composition & Branch action\\
Image generation & Image prompt, size, and reference inputs & Branch action\\
Transition-video generation & Motion prompt, frame inputs, and generation settings & Branch action\\
Keyframe-video generation & Shot prompt, keyframes, and generation settings & Branch action\\
Camera-tree validation & Shot structure, cameras, and generation order & Prefix only\\
Polling, extraction, concatenation & Execute and assemble the chosen workflow & Passthrough\\
\bottomrule
\end{tabularx}
\end{table}

\paragraph{Tool-specific representations.}
The semantic projector is a fixed mapping from a tool's arguments and observed result to named text atoms. Table~\ref{tab:atom_fields} specifies this mapping. Story and Scene Script prefer the validated result object or list, falling back to the corresponding arguments when that result is absent. Reference selection combines the requested frame with the references actually returned. Image and video projectors use generation arguments. Camera-tree fields use result values where specified, with input fallbacks for scene index, shot identifiers, and cameras. Its generation order comes from the result.

\begin{table}[t]\centering
\caption{Semantic atoms used for construction. Corresponding atom keys are aligned before cosine similarities are averaged. The two video tools share configuration fields, with the transition tool adding aspect ratio and reference count.}
\label{tab:atom_fields}
\footnotesize
\begin{tabularx}{\linewidth}{>{\centering\arraybackslash}p{2.1cm}>{\centering\arraybackslash}p{2.55cm}Y}
\toprule
Tool class & Atom keys & Contents and source\\
\midrule
Story & Narrative; style; characters; continuity & Narrative includes title, logline, synopsis, genre, audience, theme, and story text. The other atoms retain style bible, the complete character list, and continuity rules. Result preferred over arguments.\\
Scene Script & Scene $i$ & One complete scene object per list position, from the validated scenes or input scenes.\\
Reference Selection & Target frame; selected reference $i$ & Frame description or prompt; each returned reference's role, character identifier, view, description, and whether its asset belongs to the required input set.\\
Image & Image prompt; configuration & Prompt, or prompt-template name and variables; size, reference presence, and reference count.\\
Transition Video & Transition motion; configuration & Prompt; duration, resolution, audio and face options, first/last-frame presence, aspect ratio, and reference count.\\
Keyframe Video & Shot motion; configuration & Prompt; duration, resolution, audio and face options, and first/last-frame presence.\\
Camera Tree & Camera tree & Scene index, shot identifiers, generation order, and camera configuration; historical prefix only.\\
\bottomrule
\end{tabularx}
\end{table}

Scene and reference keys use list positions, so reordering changes their alignment. Empty optional atoms are omitted; an atom present on only one side receives the missing-atom treatment in Equation~\ref{eq:atom_similarity}. The Image configuration defaults to size \texttt{1024x1024}; Video defaults are duration 15, resolution \texttt{720p}, audio disabled, and face handling enabled. Transition Video additionally defaults to aspect ratio \texttt{16:9}. These are projector/runtime defaults, not constraints on every generated video. Full arguments and asset dependencies remain in exact execution records; selected asset identifiers are represented semantically through descriptions, presence, counts, or required-reference membership. For example, the two Image atoms separate the prompt text from the size/reference configuration, allowing prompt changes to be compared without embedding file locations. Tools outside the declared semantic set do not add projected stages, and unsupported branchable tools are rejected.

For atom $b$, split its complete token sequence into chunks $c_1,\ldots,c_n$ within the encoder budget. With $e(c)$ a normalized BGE-M3 CLS embedding, use
\begin{equation}
v_b=\operatorname{L2Norm}\left(\frac{1}{n}\sum_{j=1}^{n}e(c_j)\right).
\end{equation}
Only chunks within the same keyed atom are averaged. Different atoms remain separate until Equation~\ref{eq:atom_similarity}. The construction implementation uses a chunk budget of $512-N_{\mathrm{special}}$ tokens and equal atom weights. If both compared atom sets are empty, their stage similarity is one; if only one is empty, it is zero. The narrative bound in Equation~\ref{eq:stage_similarity} applies when the Story narrative atom is present on both sides. Cosine scores need not be nonnegative.

\paragraph{Comparing the decision that changed.}
For candidate $i$, let $D_i=\{(k,v_{i,k}):k\in\mathcal K_i\}$ contain its keyed current-stage atoms, where $v_{i,k}$ is the normalized embedding of atom $k$. Candidates are first separated by the executed tool $t_i$. The next pending action does not enter $D_i$. For two stages of the same tool, corresponding atoms are compared before their scores are combined:
\begin{equation}
\begin{aligned}
\sigma_k(i,j)&=
\begin{cases}
\langle v_{i,k},v_{j,k}\rangle,&k\in\mathcal K_i\cap\mathcal K_j,\\
0,&\text{otherwise},
\end{cases}\\
S_{\mathrm{atom}}(i,j)&=
\frac{\sum_{k\in\mathcal K_i\cup\mathcal K_j}w_k\sigma_k(i,j)}
{\sum_{k\in\mathcal K_i\cup\mathcal K_j}w_k}.
\end{aligned}
\label{eq:atom_similarity}
\end{equation}
We use equal atom weights. A missing atom remains in the denominator, so a structural difference is not silently removed. For Story, the narrative atom additionally bounds the fused score:
\begin{equation}
S_{\mathrm{stage}}(i,j)=
\begin{cases}
\min\{S_{\mathrm{atom}}(i,j),\sigma_{\mathrm{narrative}}(i,j)\},
&\text{shared Story narrative},\\
S_{\mathrm{atom}}(i,j),&\text{otherwise}.
\end{cases}
\label{eq:stage_similarity}
\end{equation}
Consequently, a changed narrative cannot be hidden by highly similar style and character fields. For scene scripting, corresponding scene atoms expose local changes within scripts that share substantial background.

\subsection{Historical similarity and clustering}
Current-stage similarity alone is insufficient when candidates inherit different stories or earlier decisions. After removing the exactly shared entry prefix, align the remaining historical stages by position. Let $\eta_h(i,j)$ be their stage similarity at position $h$, or zero if either stage is missing or the tools differ. With $L=\max\{|P_i|,|P_j|\}$, define
\begin{equation}
S_{\mathrm{pre}}(i,j)=
\begin{cases}
1,&L=0,\\
\min_{1\leq h\leq L}\eta_h(i,j),&L>0.
\end{cases}
\label{eq:prefix_similarity}
\end{equation}
Taking the minimum prevents several similar stages from masking a dissimilar historical decision. Within each tool group, greedy complete-link first forms prefix clusters $C_{\mathrm{pre}}$, then current-stage clusters $C\subseteq C_{\mathrm{pre}}$. The admission conditions in Equation~\ref{eq:cluster_admission} hold against every existing member. A chain of pairwise similarities therefore cannot bridge candidates that fail the within-cluster threshold. The ordering and tie rules follow below.
\paragraph{Clustering order and ties.}
The prefix contains the successful projected stages preceding the action just executed. The current-stage projection uses that executed action, including its validated result where the tool projector specifies it. The next pending action is excluded. An exactly shared entry prefix is removed before remaining stages are position-aligned. Empty prefixes are grouped separately within each executed-tool group.

Greedy complete-link processes candidates in stable identifier order. If a candidate satisfies the minimum-similarity condition for multiple clusters, it joins the one with the highest mean similarity to its members; ties use the smallest member identifier. Cluster mass ties and medoid ties also use stable identifiers. Thus, the procedure has a specified order; it is not an order-independent clustering optimum. The medoid kernel is the arithmetic mean of prefix and current-stage similarity, with self-similarity fixed to one.

\subsection{Mass propagation and optional stopping}
\paragraph{Stopping redundant proposal expansion.}
At a source representative, normalize successful action counts into semantic-cluster frequencies $\nu_{h,t}$ after proposal batch $t$. Their effective diversity and marginal gain are
\begin{equation}
H_t=-\sum_h\nu_{h,t}\log_2\nu_{h,t},
\qquad N_{\mathrm{eff}}(t)=2^{H_t},
\qquad
G_t=\frac{[N_{\mathrm{eff}}(t)-N_{\mathrm{eff}}(t-1)]_+}{b_t},
\label{eq:diversity_gain}
\end{equation}
where $b_t>0$ counts newly valid proposals. The first batch establishes a baseline; subsequent sampling stops when $G_t$ falls below a threshold or the proposal cap is reached. This local stopping rule complements frontier pruning, which chooses among already executed candidates. The defaults below include a configuration where the cap binds before gain control becomes active.
\paragraph{Mass propagation and defaults.}
Each root starts with incoming mass one. At a representative, recorded action counts include the source action when retained by the construction protocol; failure does not remove an action from the denominator in Equation~\ref{eq:frontier_mass}. Terminal and failed mass are recorded separately. Continuing mass is normalized before clustering, and the selected representative inherits its cluster's $M_C$ directly. Selected masses are not renormalized immediately after pruning; the next continuing frontier is normalized when its layer is clustered. An empty frontier ends construction, and a nonempty frontier with nonpositive total mass is an invalid construction state.

For Equation~\ref{eq:diversity_gain}, semantic-cluster frequencies are normalized over action counts with successful tool outcomes, including the source action when present. Failed and unresolved actions are excluded. In contrast, $b_t$ counts newly generated valid proposals and excludes the inherited source action. The first observed batch establishes a baseline. With no newly valid proposals, the gain test is undefined and is skipped; the proposal cap still applies. With no successful actions, effective diversity is zero. These local frequencies are separate from the frontier masses used for pruning.

The construction specification uses similarity thresholds $0.95$, retained mass $\rho=0.90$, cluster cap $B_f=4$, and gain threshold $0.25$. The default proposal cap is two, equal to the initial proposal batch, so this configuration reaches its cap before further-batch gain control can affect expansion. These are construction defaults; each experiment must report its actual settings. The proposal cap, frontier cap, and RL sibling count $K$ are distinct parameters.

\subsection{Execution identities and recovery}

A construction action is identified by the full tool name and canonicalized arguments. Its execution record additionally binds the source checkpoint and required artifact and job dependencies. Reservations are persisted before submission so a retry can reattach to its original logical job. Retry correction remains within the same decision slot and does not create another branching layer. All admitted segments and retries resolve before frontier selection. A layer interrupted by a budget or execution limit is saved as incomplete; it is not clustered from only its fastest outcomes.

Proposal draws, logical executions, and reward observations have separate identities. Repeated construction proposals can refer to one executed edge, while intentional stochastic training rollouts retain distinct evaluation identities even when their arguments coincide. Multiple references to one terminal video do not create additional independent observations. A cached score must remain bound to that immutable video, original task, and compatible evaluator configuration.

\paragraph{Recorded submission reuse.}
An archived T26 leaf execution contains one initial submission result and 299 results marked \texttt{reused\_submission=true}, all referring to the same provider task. The task registry links that task to one successful video asset. This abnormal repeated-call loop illustrates submission-level idempotency: repeated calls reattach to an existing job. It does not provide a representative training-cache hit rate or a billing comparison. In particular, the exact-reuse counters in the 12 archived construction snapshots are zero; frontier compression cannot be counted as execution-cache savings.

\subsection{Terminal completion and training sources}
\label{app:sources}

The completion plan scans actions stored under construction representatives. An action is eligible when it has a successful execution status, is nonterminal, and has both a next checkpoint and the saved arguments for its pending call. The task identity binds the representative, source-action fingerprint, and continuation checkpoint. Execution resumes that checkpoint with the pending call, disables stopping at later decision boundaries, and retains the original source-action association. Existing valid completion records are reused. Passthrough checkpoints do not independently create completion tasks, and arbitrary failed actions are not admitted by this selector. Recovery of failures follows a separate declared retry policy. The terminal evaluator verifies the completed artifact and stores a score with its schema and provenance; a success flag alone is insufficient.

Training export uses a different test. The layered-tree manifest accepts verified successful source actions at original representatives, including intermediate actions without a terminal descendant. It checks the task thread, source checkpoint, pending tool, tool schema, and resumable lineage. The stored proposal history must end with exactly one pending tool call; this call is removed from the actor prompt, and the remaining tool-call/result pairs must be complete. Future continuation messages and reference action arguments remain outside that prompt. The unassisted export excludes records marked as recovery-assisted. A separately evaluated assisted condition must identify that provenance explicitly.

Rows are deduplicated by task thread, source checkpoint, and full tool action, with matching original histories required for duplicates. Multiple successful actions at one checkpoint therefore produce multiple rows but only one distinct member of $\mathcal C$. The row sampler and any source or stage reweighting define $d_{\mathcal C}$; no weight is inferred from the construction masses. The manifest records row counts and distinct source counts by stage, together with the actual sampler. This local-success filter can change training-state coverage, even though it does not require a successful final video or an available reward for every newly sampled action.

Budget allocation for agentic tree search is also studied by InfoTree~\citep{hu2026infotree}. Our construction uses proposal frequency and semantic similarity to allocate further expansion; video rewards enter subsequent learning.

Pruning limits further branching, but a discarded endpoint can still receive one terminal completion. Completion and scoring may overlap training; a group sees only scores available when its bank is frozen. The selected expansion representatives, completion tasks, training sources, and scored leaves therefore remain distinct sets. Uniform row sampling would weight a source checkpoint by its row multiplicity, whereas uniform sampling of distinct sources would not; the actual sampler must be declared.

\section{Reward Estimation and Execution Reuse}
\label{app:reward_details}

\subsection{Retrieval inputs and scoring}
\label{app:retrieval}
Reward retrieval first restricts the frozen candidate pool to the source checkpoint and actual tool identity. A tool policy selects argument fields by dotted paths; an empty field list selects the complete argument object, which is the default configuration. Each projection is serialized as compact JSON with sorted keys. Complete equal serializations receive score one. If either projection lacks a required field, its pair receives zero. Otherwise, the query/candidate pair is passed to \texttt{BAAI/bge-reranker-v2-m3}, and a sigmoid maps the scalar classification logit into $[0,1]$. The implementation tokenizes each pair with padding and truncation, using a default maximum length of 512 tokens. This limit and the selected fields are recorded with the reward configuration.

Candidates are sorted by decreasing score and then checkpoint identifier, and only the first $K_{\mathrm{ret}}$ are passed to the reward aggregator. Candidates without compatible observed scores are removed from that bounded set without replacement. The reranker is distinct from the BGE-M3 atom encoder: it compares argument projections before a new action executes, whereas construction compares tool-specific atoms from executed stages. Equal projected arguments can omit dependencies relevant to execution, so even a score of one does not authorize reuse. Pair truncation and projection choice are additional sources of retrieval error; the frozen bank controls evidence consistency, not estimation accuracy.

\subsection{Direct evaluation and retrieved subtree values}
For $N_k>0$ distinct compatible terminal evaluations $\mathcal E_k$ of one checkpoint and action, the direct estimate is
\begin{equation}
\widehat Q_k^{\mathrm{direct}}=\frac{1}{N_k}\sum_{e\in\mathcal E_k}r_{\mathrm{term}}(x,\tau_e).
\label{eq:empirical_q}
\end{equation}

Equation~\ref{eq:empirical_q} averages distinct evaluations of one exact checkpoint and action. Independent fresh continuations under the declared $\mu$ provide a Monte Carlo estimate of its downstream value. An exact-action empirical-bank baseline can instead average compatible stored descendants, but selective expansion, historical continuation policies, and incomplete scoring can change that population. Exact action identity alone does not establish unbiasedness under the current $\mu$.

The main cache-based estimator in Equations~\ref{eq:cache_subtree_mean} and~\ref{eq:cache_performance} explicitly includes similar alternative actions. It first deduplicates candidate identities and each candidate's terminal-leaf identities, accepts only real scores with the required evaluator schema, and averages leaves within each candidate before normalizing similarities. Completion flags and successful tool returns are not terminal video scores. Unscored candidates are excluded without extending the bounded retrieval set. The existing retriever supplies similarities in $[0,1]$; no additional softmax, confidence multiplier, or similarity threshold is introduced. A score of one can result from identical projected content even when full tool arguments differ, so it cannot replace the exact execution check.

\subsection{Frozen banks and asynchronous backfill}
A group's first valid rubrics request captures the full eligible candidate pool and its available leaf scores. Subsequent action queries rerank that same pool rather than sharing one fixed Top-$K_{\mathrm{ret}}$ list. The snapshot persists its group/source identity, score schema, candidate arguments, leaf identities and scores, and integrity hash. Reusing a group identity with a different source or policy is invalid. A bank that is empty or unscored remains so for that group; scores completed later are visible only to new groups. The cache mode does not retroactively reinsert an already returned action with a revised score. Proxy rewards are never written as real leaf observations.

Exact matches and approximate candidates use the same reward estimator. Real execution follows its own lookup: compatible completed work can be reused, while a miss submits or reattaches a continuation even when proxy feedback is already available. Intentional fresh-evaluation conditions retain separate outcome identities. Reused observations remain correlated evidence, and replaying historical policy actions would additionally require behavior probabilities and an explicit replay rule; retrieving historical outcome scores does not itself replay those actions.

\subsection{Reward cases and local training records}
\begin{table}[t]\centering
\caption{Execution reuse and reward availability for a valid branch action. Availability requires compatible rubrics scores in the group's frozen bank. Malformed actions receive a valid zero reward under the separate format rule.}
\label{tab:reward_cases}
\small
\begin{tabularx}{\linewidth}{>{\centering\arraybackslash}p{1.5cm}>{\centering\arraybackslash}p{1.65cm}Y Y}
\toprule
Exact reuse & Proxy available & Current training record & Execution action\\
\midrule
Yes & Yes & Available scalar reward $R_g(c,a)$ & Reuse completed work\\
No & Yes & Same scoring configuration & Submit or attach a continuation\\
Yes & No & Unavailable; mask action & Reuse work; completion alone supplies no score\\
No & No & Unavailable; mask action & Continue and score for future banks\\
\bottomrule
\end{tabularx}
\end{table}

Branch status is verified from the original checkpoint and frozen branching-tool policy. A malformed branch action or incorrect tool name has reward zero and availability one. A valid branch action without a usable rubrics estimate has availability zero, even when its arguments pass validation. Nonbranch actions follow their separate validation rule; defining this case does not add nonbranch targets or unmask historical tokens. The checkpoint dataset described here targets branch decisions. Historical feedback records use their original availability requirements, as described below.

Each collected group retains its exact source, pending tool, actor version, continuation/evaluator identities, bank snapshot, and all sampled action records. Availability filtering masks unscored records before group statistics and does not relabel the remaining actions as a newly sampled group. Tree refreshes and new terminal scores affect future collection contexts or banks. The exact, direct-evaluation, and retrieval-based conditions remain distinct in reporting.

\paragraph{Historical feedback configuration.}
The earlier reward-query cases and semantic-versus-uniform analysis use archived rubrics scores under their original evaluation configuration and compatible leaf sets. The format and rubrics weights are those in Equation~\ref{eq:training_reward}; the rubrics configuration and its completeness requirements differ from the main run. Malformed actions and unavailable observations remain distinct cases. These archived analyses do not reproduce the complete training condition of ReelBranch RL.

\paragraph{Sharing completed work.}
Restoring a checkpoint avoids repeating the workflow before the selected decision. For $K$ single-continuation evaluations, let $C_{\mathrm{pre}}$ be the prefix cost, $C_{\mathrm{post}}^{(k)}$ the cost after candidate $k$, and $C_{\mathrm{manage}}$ the checkpoint-management cost:
\begin{equation}
\begin{aligned}
C_{\mathrm{restart}}&=K C_{\mathrm{pre}}+\sum_k C_{\mathrm{post}}^{(k)},\\
C_{\mathrm{checkpoint}}&=C_{\mathrm{pre}}+\sum_k C_{\mathrm{post}}^{(k)}
+C_{\mathrm{manage}}.
\end{aligned}
\label{eq:cost}
\end{equation}
For scene scripting, this shares the completed narrative and available assets. Equation~\ref{eq:cost} attributes the savings to avoided prefix executions after checkpoint-management overhead. When most work lies in new image generation, video synthesis, and evaluation after the checkpoint, those suffix costs can dominate. Frontier pruning controls further construction, whereas exact reuse avoids repeating compatible work that has already been completed. The cost-accounting protocol in Appendix~\ref{app:evaluation} separates these effects and includes initial tree construction, restoration, failures, and evaluator calls in whole-run cost.

\paragraph{Preserving the meaning of a reused result.}
An execution is reusable only when its exact source checkpoint, tool arguments, and required dependencies match its execution contract. A retry can resume the same logical job, and an immutable terminal video can retain its compatible evaluator result. An intentional new stochastic rollout is a new evaluation even when its arguments match an earlier draw; replacing it with an old outcome would suppress the requested environment sampling. The distinct roles of proposal draws, logical executions, and reward observations are detailed in Appendix~\ref{app:tree}.

\section{Expanded Construction and Collection Algorithms}
\label{app:algorithm}

Algorithm~\ref{alg:reelbranch_details} expands the overview in Algorithm~\ref{alg:reelbranch}; Algorithm~\ref{alg:collect_group} specifies collection of one sibling group.

\begin{algorithm}[t]
\caption{\method{}: construction, terminal completion, and local learning}
\label{alg:reelbranch_details}
\small
\begin{algorithmic}[1]
\Require Roots $\mathcal R_0$; builder $\pi_{\mathrm{build}}$; actor $\pi_{\theta_0}$; continuation $\mu$; evaluator $\operatorname{Eval}$
\Require Construction, export/sampling, reward, and training settings $\Xi_{\mathrm{build}},\Xi_{\mathrm{data}},\Xi_{\mathrm{reward}},\Xi_{\mathrm{train}}$
\Ensure Recoverable tree $\mathcal T$, outcome bank $\mathcal B_{\mathrm{live}}$, and trained actor $\pi_\theta$
\Statex \textit{Construct bounded decision segments}
\State $\mathcal T\gets\operatorname{InitializeTree}(\mathcal R_0)$; $\ell\gets0$; $b\gets B_{\mathrm{build}}$
\State $\omega_r\gets1$ for each $r\in\mathcal R_0$
\While{$\mathcal R_\ell\neq\varnothing$ \textbf{and} $b>0$}
    \State $(\mathcal T,F_\ell,\{n_{r,a}\},b,\mathrm{resolved})\gets\operatorname{ExpandLayer}(\mathcal T,\mathcal R_\ell,\pi_{\mathrm{build}},\Xi_{\mathrm{build}},b)$
    \If{$\neg\mathrm{resolved}$ \textbf{or} $F_\ell=\varnothing$}
        \State \textbf{break} \Comment{Preserve executed and unresolved records}
    \EndIf
    \State Compute frontier masses $q_i$ using \eqref{eq:frontier_mass}
    \State $\mathcal H_\ell\gets\bigcup_t\operatorname{CompleteLink}(\{i\in F_\ell:t_i=t\},S_{\mathrm{pre}},\tau_{\mathrm{pre}})$
    \State $\mathcal K_\ell\gets\bigcup_{H\in\mathcal H_\ell}\operatorname{CompleteLink}(H,S_{\mathrm{stage}},\tau_{\mathrm{stage}})$
    \State Sort clusters by $M_C=\sum_{i\in C}q_i$; retain $J$ clusters using \eqref{eq:frontier_pruning}
    \State Choose one weighted medoid per retained cluster using \eqref{eq:representative}
    \State $\mathcal R_{\ell+1}\gets$ their actual endpoint checkpoints; assign each its cluster mass
    \State $\ell\gets\ell+1$
\EndWhile
\Statex \textit{Prepare terminal evidence and training sources}
\State $\mathcal U\gets\operatorname{CompletionPlan}(\mathcal T)$ \Comment{Successful, nonterminal, resumable actions}
\State $\mathcal B_{\mathrm{live}}\gets\operatorname{LoadCompatibleScores}(\mathcal T)$
\State Start completion and scoring workers for $\mathcal U$ under $\mu,\operatorname{Eval}$; publish real scores to $\mathcal B_{\mathrm{live}}$
\State $(\mathcal C,d_{\mathcal C})\gets\operatorname{ValidateTrainingManifest}(\mathcal T,\Xi_{\mathrm{data}})$
\Statex \textit{Collect local actions and optimize concurrently}
\State $\theta\gets\theta_0$; $v\gets0$; $\mathcal Q\gets\varnothing$; register collection context
\State \Call{Publish}{$\pi_\theta,v$}; start \textsc{CollectGroup} workers (Algorithm~\ref{alg:collect_group})
\While{the training budget in $\Xi_{\mathrm{train}}$ remains}
    \State $\mathcal B\gets\operatorname{TakeReadyGroups}(\mathcal Q,v,\Xi_{\mathrm{train}})$
    \State Optimize $\theta$ with \eqref{eq:async_loss}; advance $v$ only when an update is applied
    \State \Call{Publish}{$\pi_\theta,v$}
\EndWhile
\State Close collection; drain accepted background work and preserve unresolved task identities
\State \Return $(\mathcal T,\mathcal B_{\mathrm{live}},\pi_\theta)$
\end{algorithmic}
\end{algorithm}
\begin{algorithm}[t]
\caption{Collection of one local sibling group in Algorithm~\ref{alg:reelbranch_details}}
\label{alg:collect_group}
\small
\begin{algorithmic}[1]
\Require Registered source sampler, live bank, continuation/evaluator, and reward configuration; group size $K$
\Procedure{CollectGroup}{}
    \State $c\sim d_{\mathcal C}$; $u\gets u(c)$; $v_b\gets\operatorname{ActiveVersion}()$; allocate group identity $g$
    \State $\{a^{(k)}\}_{k=1}^K\overset{\mathrm{iid}}{\sim}\pi_{v_b}(\cdot\mid s(c),u)$; retain log-probabilities $\boldsymbol\ell_k^r$ and masks $\mathbf m_k$
    \State Register lazy snapshot $\mathcal B_g$ \Comment{Capture the full pool at the first rubrics request}
    \For{$k=1,\ldots,K$ \textbf{in parallel}}
        \State $(R_{g,k},z_{g,k})\gets\operatorname{EstimateReward}(c,a^{(k)},\mathcal B_g,\Xi_{\mathrm{reward}})$
        \If{the valid action requires rubrics evaluation}
            \State \Call{AcceptExecutionRequest}{$c,u,a^{(k)},\mu,\operatorname{Eval}$}
            \Statex \hspace{\algorithmicindent}\hspace{\algorithmicindent}\Comment{Persist identity/payload; background worker checks exact reuse, then continues on a miss}
        \EndIf
    \EndFor
    \State $\mathcal G_g\gets\{(c,u,a^{(k)},\boldsymbol\ell_k^r,\mathbf m_k,R_{g,k},z_{g,k},v_b)\}_{k=1}^K$
    \State \Call{Enqueue}{$\mathcal Q,(g,\mathcal B_g,\mathcal G_g)$} \Comment{Retain all records; mask unavailable rewards}
\EndProcedure
\end{algorithmic}
\end{algorithm}

Here $\Xi_{\mathrm{build}}$ contains construction budgets and selection settings; $\Xi_{\mathrm{data}}$ specifies export eligibility, row sampling, and manifest refreshes; $\Xi_{\mathrm{reward}}$ specifies retrieval, score compatibility, and reward mixing; and $\Xi_{\mathrm{train}}$ contains the reference policy, optimizer, normalization, and staleness settings. \textsc{ExpandLayer} stops segments at the next decision boundary and saves unresolved progress if interrupted. \textsc{TakeReadyGroups} requires original group records, resolved availability, admissible versions, and required forward fields; it does not wait for a new terminal video for every action. Numeric transport placeholders for unavailable rewards never enter group statistics.

The PPO-style action-masked update~\citep{schulman2017ppo} follows the reward--advantage stage. Construction-layer completion, record-group readiness, and background-video completion are separate boundaries.

\section{Interpretation of the Local Advantage}
\label{app:credit}

\paragraph{A reference result for complete fresh comparisons.}
The following derivation concerns direct terminal evaluation with every reward available, rather than the default retrieval-based estimator. Fix a checkpoint $c$ and continuation $\mu$. Assume $K$ independent on-policy action draws, integrable returns, and valid differentiation under the expectation. Write $R_i$ for the terminal-return estimate assigned to action $i$, allowing a fixed-size mean of independent continuations when it remains conditionally unbiased. Let $S_i=\nabla_\theta\log\pi_\theta(a_i\mid c)$ and $g=\E[S_iR_i]=\nabla_\theta\E_a[Q^\mu(c,a)]$. More precisely, require $\E[R_j\mid a_1,\ldots,a_K,c]=Q^\mu(c,a_j)$ for every $j$; conditionally unbiased evaluation with independent continuation randomness across actions is sufficient. Since $\E[S_i]=0$, independence of the action draws then implies $\E[S_iR_j]=0$ for $j\neq i$. For $\bar R=K^{-1}\sum_jR_j$,
\begin{equation}
\E\left[\frac{1}{K}\sum_iS_i(R_i-\bar R)\right]
=\left(1-\frac{1}{K}\right)g.
\label{eq:scale}
\end{equation}
Using $b_{-i}=(K-1)^{-1}\sum_{j\neq i}R_j$ gives $\E[K^{-1}\sum_iS_i(R_i-b_{-i})]=g$. Equation~\ref{eq:scale} describes the unclipped, unnormalized action-level score-function estimator under these assumptions. Per-action length normalization, standard-deviation normalization, clipping, outcome-dependent selection, and arbitrary replay require separate analysis. The derivation does not establish a variance reduction theorem.

Conditioning on an exact checkpoint removes variation in the prefix from the comparison. It leaves variation due to the sampled action, continuation decisions, and tools. Repeated continuations estimate this residual noise; common random numbers are an optional experimental control only when the environment supports a meaningful shared-randomness contract. An execution reused across several records remains one underlying observation for uncertainty estimation.

\paragraph{The implemented availability-aware estimator.}
For $n_g\geq2$, Equation~\ref{eq:advantage} uses the mean of available rewards. The GRPO normalization setting uses $d_g=s_g+\epsilon$, where $s_g$ is the sample standard deviation with denominator $n_g-1$; the centered setting uses $d_g=1$. The inherited GRPO implementation uses baseline zero and scale one for a singleton, giving $\widehat A=R/(1+\epsilon)$ when standard-deviation normalization is enabled and $\widehat A=R$ otherwise. This is an uncentered single-action signal, not a sibling preference. The numerical default is $\epsilon=10^{-6}$. An empty scored group has zero reward-driven advantages and masks. The main run uses standard-deviation normalization (Table~\ref{tab:manifest}). Its frequencies of empty, singleton, and larger scored groups are not available in the retained summaries. Lemma~\ref{lem:advantage_perturbation} applies only to groups with $n_g\geq2$ under a fixed availability mask; the fraction of actual updates covered by this comparison is therefore not quantified. Counts from the historical cohorts in Appendices~\ref{app:offline_mechanisms} and~\ref{app:hyperparameter_sensitivity} do not supply these main-run frequencies.

A frozen bank makes the reward function stable within the comparison. It does not make the retrieved proxy unbiased for $Q^\mu$, and action-dependent availability prevents applying the complete-group derivation above to a selected subset. Clipping and tokenwise correction introduce additional differences. Accordingly, the theoretical reference explains the role of a common context and baseline, while estimator calibration and availability effects are empirical questions.

Finally, the state distribution $d_{\mathcal C}$ and continuation $\mu$ in Equation~\ref{eq:local} differ in general from the occupancy and future decisions of the deployed actor. Local improvements can interact adversely when composed across multiple steps. Evaluation from the root, stage-wise replacement studies, and continuation-refresh ablations characterize this gap separately from proxy-estimation error.

\section{Asynchronous Execution Details}
\label{app:async_details}

\subsection{Scheduling priorities}

Distributed workers still wait for the slowest rank at each micro-step. Equal total token counts need not balance these individual barriers. For a record with effective length $L_i$, use the work proxy $w_i=\alpha L_i+L_i^2$, $\alpha\geq0$. If $M_{r,m}(\mathcal P)$ contains records assigned to rank $r$ at micro-step $m$, choose a feasible schedule by
\begin{equation}
\min_{\mathcal P\in\mathcal F}C_{\mathrm{micro}}(\mathcal P),
\qquad
C_{\mathrm{micro}}(\mathcal P)=\sum_{m=1}^{M(\mathcal P)}\max_{1\leq r\leq D}
\sum_{i\in M_{r,m}(\mathcal P)}w_i.
\label{eq:micro}
\end{equation}

Here $D$ counts ranks and $M(\mathcal P)$ counts synchronized micro-steps. The implemented scheduler preserves the batch sample multiset and equal record counts per rank. Version-aware forward dispatch also balances behavior-version composition; optimizer dispatch uses one fixed model version. Sibling membership is retained at the batch level, but micro-step balancing does not require siblings to share a rank. This objective targets synchronized computation; it does not model external-tool latency.

Write $W_{r,m}=\sum_{i\in M_{r,m}}w_i$ and $W_r=\sum_m W_{r,m}$. The bounded search in Section~\ref{sec:async_balance} compares feasible schedules lexicographically by
\begin{equation}
\left(C_{\mathrm{micro}},\;
\max_m\bigl[\max_r W_{r,m}-\min_r W_{r,m}\bigr],\;
\max_r W_r-\min_r W_r\right).
\end{equation}
The first component is the predicted synchronized critical path in Equation~\ref{eq:micro}. The second breaks ties using the worst micro-step imbalance; the third uses total rank imbalance. The implementation preserves equal sample counts per rank and the full batch sample multiset. In version-aware forward dispatch, exchanges are restricted to the same behavior version; optimizer dispatch has no version partition. Micro-step balancing and UID-group co-location are alternative modes in the frozen configuration, so the former does not imply rank-level sibling-group atomicity. The search is bounded rather than iterated to convergence. Load estimates must use the effective sequences processed by the relevant forward or training worker; the linear--quadratic proxy does not assume identical attention implementations across backends.

\subsection{Cleanup and version lifecycle}
For current trainer version $v$ and staleness limit $S$, define $\mathcal V_{\mathrm{valid}}=[v-S,v]$. Each live record $x$ in a group has one of three states:
\begin{equation}
\operatorname{state}(x)=
\begin{cases}
\mathrm{DELETE},&\operatorname{version}(x)<v-S,\\
\mathrm{KEEP},&\operatorname{version}(x)\in\mathcal V_{\mathrm{valid}}
                 \text{ and required proofs are ready},\\
\mathrm{WAIT},&\text{otherwise}.
\end{cases}
\end{equation}
Here KEEP/WAIT/DELETE refer to version and processing readiness, not to whether a reward is available. A resolved unavailable score remains explicitly masked; it is not a reason to wait for a frozen bank to acquire new evidence. The cleanup decision is atomic at group granularity. A missing forward result is a reason to wait, not evidence that the record is stale. The original collection task is restored only when all live records are in DELETE. Terminating the old attempt releases its flow-control permit; the replacement attempt obtains a new permit. Queue claims separately track ownership of stage work. The cleanup watermark records the latest version boundary below which records are obsolete. The driver preserves updates to this watermark while cleanup is in progress, and validates late rollout writeback against that watermark before and after insertion.

\paragraph{Background acceptance and shutdown.}
Background requests retain the raw recovery payload and immutable source/action identity before acceptance. Durable queue capacity is separate from active worker capacity, so a busy executor need not hold the foreground reward request open. A failure to persist a request is an admission error rather than an unavailable performance score. Exact lookup and continuation execution can finish after the associated action record has already been consumed. Their terminal observations affect future group snapshots only.

Queued requests and interrupted lookups can be recovered from their records. An interrupted external submission or running job may instead have an uncertain outcome; the system preserves that state and checks its original identity before any retry. It does not assume an external provider guarantees exactly-once execution. Normal shutdown closes collection and drains accepted work within the configured shutdown policy. Failed evaluations, unavailable scores, or uncertain jobs remain explicit outcomes, and a completed optimizer run alone does not establish successful completion of the background workload. Preserving task records supports later recovery without discarding successful artifacts or changing the source action.

\paragraph{Version proofs and weight publication.}
The rollout version identifies the behavior checkpoint that sampled an action. Actor-forward records both that sample version and the checkpoint actually evaluated; they must agree before training. Reference-forward records completion for the same sample context and separately identifies the frozen reference model. Its sample-version proof is bookkeeping, not a statement that reference weights equal behavior weights. All siblings must share one behavior version, and mixed-version groups remain excluded while cleanup resolves them. The continuation configuration and frozen reward-bank snapshot are additional independent identities. For weight publication, the ledger records shard readiness and receiver activation; an incomplete or failed version transaction cannot authorize serving partially updated weights.

Weight propagation publishes immutable local shards while receivers transfer and prefetch them in parallel. A ledger records readiness, and activation occurs only at a batch boundary after the complete checkpoint is available. Newer admissible work is prioritized; older records can fill a batch subject to the same staleness bound.

\paragraph{Correction and masking.}
Equations~\ref{eq:truncation} and~\ref{eq:carrier} define the weights and the step-specific local surrogate. Engine weights are computed once after actor-forward; lag weights are recomputed at each optimizer update. Reward-availability filtering first removes unscored records from reward statistics and their action-token masks. Optional token- or sequence-level rejection further changes the action-token mask in addition to changing importance weights. These operations have different normalization effects and are recorded separately. Equation~\ref{eq:async_loss} specifies the masked update; Appendix~\ref{app:loss} defines its dual-clip surrogate and numerical guards.

\section{Corrected Optimization Objective}
\label{app:loss}

\subsection{Engine and policy-lag factors}
Delayed records introduce two sources of probability mismatch. First, the rollout and training engines may assign different probabilities at the same checkpoint. Second, the policy may change between collection and optimization. For action token $y_{i,j}$ with history $h_{i,j}$, let $\ell^r_{i,j}$, $\ell^o_{i,j}$, and $\ell^{\theta_n}_{i,j}$ denote the rollout, same-checkpoint training-engine, and current log-probabilities. The corresponding ratios factor as
\begin{equation}
\begin{aligned}
&\underbrace{e^{\ell^o_{i,j}-\ell^r_{i,j}}}_{\rho^e_{i,j}}
\underbrace{e^{\ell^{\theta_n}_{i,j}-\ell^o_{i,j}}}_{\rho^{l,n}_{i,j}}\\
&\qquad=\frac{\pi_{\theta_n}(y_{i,j}\mid h_{i,j})}{\pi^{\mathrm{roll}}_{b_i}(y_{i,j}\mid h_{i,j})}.
\end{aligned}
\label{eq:factorization}
\end{equation}
We apply IcePop's two-sided filter~\citep{ling2025every} to the engine ratio and cap the ratio due to policy lag. Their product is fixed within each optimizer step. This weight defines the step-specific surrogate $r^{(n)}_{i,j}(\theta)$ and its score-function gradient; Appendix~\ref{app:loss} gives the clipping and differentiation rules.

Let $\widehat A_i$ be the local advantage, $\tilde m_{i,j}$ the retained action-token mask, $N_i=\sum_j\tilde m_{i,j}$ the retained token count, and $\mathcal B_+=\{i:N_i>0\}$ the actions that contribute to the update. We optimize
\begin{equation}
\begin{aligned}
\mathcal L_n(\theta)
&=\frac{1}{|\mathcal B_+|}\sum_{i\in\mathcal B_+}
\frac{1}{N_i}\sum_j\tilde m_{i,j}\\
&\quad\cdot\ell_{\mathrm{dc}}\bigl(\widehat A_i,r^{(n)}_{i,j}(\theta)\bigr)
+\beta\mathcal D_{\mathrm{ref}}(\theta),
\end{aligned}
\label{eq:async_loss}
\end{equation}

Here $\ell_{\mathrm{dc}}$ is the dual-clip PPO surrogate, and $\mathcal D_{\mathrm{ref}}$ is KL regularization against the frozen reference. Unavailable actions receive no policy gradient, and an entirely masked batch is skipped. Filtering and clipping introduce bias, so the update does not exactly recover on-policy learning. These corrections address probability mismatch, not retrieval error or action-dependent reward availability.

For record $i$, $y_{i,j}$ is action token $j$ and $h_{i,j}$ is its conditioning history. Rollout log-probabilities include the sampling transformations. The same-checkpoint training-engine probabilities must use compatible tokenization and probability transformations. Equation~\ref{eq:factorization} is a conditional token identity, not a trajectory-level importance correction.

We filter the first factor using the two-sided rule employed by IcePop~\citep{ling2025every} and cap the second factor:
\begin{equation}
w^e_{i,j}=\begin{cases}
\rho^e_{i,j},&c_e^-\leq\rho^e_{i,j}\leq c_e^+,\\
0,&\text{otherwise},
\end{cases}
\qquad
w^{l,n}_{i,j}=\min(\rho^{l,n}_{i,j},c_l).
\label{eq:truncation}
\end{equation}
The thresholds satisfy $0<c_e^-\leq c_e^+$ and $c_l>0$. The engine weight is computed once after actor-forward. The lag weight is recomputed at every optimizer step. Let $w^{(n)}_{i,j}=w^e_{i,j}w^{l,n}_{i,j}$ and hold this value fixed during that step's differentiation. To make its role in the gradient explicit, define the local surrogate argument
\begin{equation}
r^{(n)}_{i,j}(\theta)=w^{(n)}_{i,j}
\exp\bigl(\ell^\theta_{i,j}-\ell^{\theta_n}_{i,j}\bigr).
\label{eq:carrier}
\end{equation}
At $\theta=\theta_n$, its value is $w^{(n)}_{i,j}$ and its gradient is $w^{(n)}_{i,j}\nabla_\theta\log\pi_\theta(y_{i,j}\mid h_{i,j})|_{\theta_n}$. In this differentiation, both $w^{(n)}_{i,j}$ and $\ell^{\theta_n}_{i,j}$ are constants. This is the precise meaning of the stop-gradient implementation below; the coefficients are refreshed at the next optimizer step.
\paragraph{Ideal ratios and numerical evaluation.}
Equation~\ref{eq:factorization} uses exact exponential ratios on an observed token history. The documented numerical implementation instead evaluates $\exp(\clip(\Delta,-20,20))$ for each log-ratio difference $\Delta$. These guarded values are used in Equation~\ref{eq:truncation}. The guard prevents extreme exponentiation; it does not preserve the exact ratio factorization when active. It is distinct from the engine acceptance thresholds and the lag cap, and must be reported separately.

\paragraph{The surrogate and the differentiation point.}
At step $n$, compute $w^{(n)}_{i,j}$ using $\theta_n$ and freeze it. The local function $r^{(n)}_{i,j}(\theta)$ in Equation~\ref{eq:carrier} is differentiated with respect to the free variable $\theta$ at $\theta_n$. Its implementation at the current parameter value can be written
\begin{equation}
\operatorname{sg}(w^e_{i,j}w^{l,n}_{i,j})
\exp\!\left(\ell^\theta_{i,j}-\operatorname{sg}(\ell^\theta_{i,j})\right).
\end{equation}
Stop-gradient is a computational-graph operation: its forward value equals its input and its derivative is zero. The exponential therefore has forward value one and supplies the score-function derivative. It must not be simplified to a constant before differentiation. The step-indexed function in Equation~\ref{eq:carrier} expresses the same forward value and first derivative without treating stop-gradient as an ordinary real-valued function.

\subsection{Dual clipping and masks}
For advantage $A$ and nonnegative surrogate argument $r$, define the minimization-form PPO loss
\begin{equation}
\phi(A,r)=\max\{-Ar,\;-A\clip(r,1-\epsilon_l,1+\epsilon_h)\},
\label{eq:ppo_loss}
\end{equation}
where $0<\epsilon_l<1$ and $\epsilon_h>0$. Dual clipping~\citep{ye2020moba} additionally bounds the negative-advantage loss:
\begin{equation}
\ell_{\mathrm{dc}}(A,r)=
\begin{cases}
\phi(A,r),&A\geq0,\\
\min\{-c_d A,\phi(A,r)\},&A<0,
\end{cases}
\qquad c_d>1.
\label{eq:dual_clip}
\end{equation}
Equations~\ref{eq:ppo_loss}--\ref{eq:dual_clip} define the function used in Equation~\ref{eq:async_loss}. Away from clipping boundaries, a branch where $\ell_{\mathrm{dc}}(A,r)=-Ar$ contributes $-A w^{(n)}_{i,j}\nabla_\theta\ell^\theta_{i,j}|_{\theta_n}$; a constant clipped branch contributes zero. Thus the carrier's derivative alone is not the derivative of the final loss. At boundaries, the implementation's subgradient convention applies.

\paragraph{Clipping placement and masks.}
The supplied factorized variant applies PPO and dual clipping to the combined argument $r^{(n)}$. This is not generally equivalent to $w^e\ell_{\mathrm{dc}}(A,r^{\mathrm{lag}})$: moving the engine weight outside changes the clipping regions and can change gradients. The IcePop citation supports the two-sided engine filter; it does not make these two surrogate placements interchangeable. Likewise, a capped lag weight is held fixed and applied to a score-function gradient, rather than differentiated through the cap.

Let $m_{i,j}$ mark action tokens, $\zeta_i=z_{g,k}$ their record's reward availability, and $z_{i,j}$ be an optional rejection mask. Equation~\ref{eq:async_loss} uses $\tilde m_{i,j}=\zeta_i m_{i,j}z_{i,j}$, averaging over retained tokens within each action, then over retained actions. Unlike a zero mask, a zero engine weight suppresses gradients but retains the token in the normalization; Equation~\ref{eq:ppo_loss} may also retain a nonzero loss constant at $r=0$ for $A<0$. KL masking is specified separately. Fully masked actions and groups are counted; no update is taken when $\mathcal B_+$ is empty. Baselines use the same reduction and declared reference-KL estimator.

\section{Evidence Scope and Validation Criteria}
\label{app:evaluation}

Table~\ref{tab:evidence_scope} connects the reported evidence to its unit of analysis. Video-quality aggregates, historical feedback queries, runtime intervals, and one execution trace answer different questions. The training configuration in Appendix~\ref{app:manifest} records one resumed training history; resumption is not an independent seed. Table~\ref{tab:main} reports the aggregate quality scores; Appendix~\ref{app:additional_backbones} gives the corresponding VBench six-dimension breakdown. The following criteria specify unresolved validation questions; no comparator training or independent continuation test is reported here.

\begin{table}[htbp]\centering
\caption{Scope of the reported evidence. Counts refer to the record named in each row and are not interchangeable sample sizes.}
\label{tab:ablations}\label{tab:evidence_scope}
\small
\begin{tabularx}{\linewidth}{@{}>{\raggedright\arraybackslash}p{2.6cm}>{\raggedright\arraybackslash}p{2.6cm}YY@{}}
\toprule
Record & Unit / count & Supported measurement & Boundary\\
\midrule
Updated quality scores & Nine configurations & Reported aggregate differences for complete configurations & No component attribution or estimate of training-seed variation\\
Semantic weighting & 3,710 complete five-action groups & Change in historical rubrics-score spread at fixed retrieved candidates & Earlier scoring configuration; no independent action-quality outcomes\\
Retrieval sensitivity & 305 unique actions in 64 archived groups & Reward availability and paired reward changes & Fixed banks; candidate counts do not establish main-run admission behavior\\
Runtime record & 69.62 h; 146 updates & Host-call overlap and scored-group writebacks & One run; no matched synchronous cost comparison\\
Execution audit & One four-shot attempt; 43 calls & 26 branch decisions and an asset-linked eight-generation-decision path & Historical ReelBranch RL trace; no population horizon estimate\\
\bottomrule
\end{tabularx}
\end{table}

\subsection{Independent feedback validation}
\label{app:feedback_validation_plan}

Ranking accuracy requires new-action outcomes independent of the evidence used to predict them. Fix checkpoints and candidate actions before observing their continuations; freeze the bank, evaluator, and continuation agent $\mu$. Semantic and uniform estimators must use the same retrieved candidates and compatible leaves. Exclude a reference video if it, or a duplicate descendant, contributed to either prediction. Repeated independent continuations then provide a common reference for both estimators, using the reward definition being tested, with identical evaluator settings and availability requirements.

Report availability, failed executions, and unscored outputs separately from prediction error and within-checkpoint ordering. For pairs with ordered reference means, score predicted agreement as one, a predicted tie as one-half, and reversal as zero; report reference ties separately. Average paired estimator differences within checkpoint and resample root tasks for uncertainty, retaining dependence among sibling actions. Distinguishing true rankings requires these linked outcomes; feedback spread alone measures only whether the estimator supplies different values.

\subsection{Component attribution and deployment}

A component comparison must retain the same starting actor, tools, evaluator, and declared budget. Weighting variants share initial checkpoints and banks, retrieval/compatibility rules, reward composition, and bank-refresh rules. A comparison of local and trajectory-level baselines additionally fixes feedback and gradient-eligible tokens; changing token masks is a separate condition. Full-trajectory GRPO~\citep{shao2024deepseekmath} or adaptations of branching RL~\citep{ji2025treesearch,he2026bpo,li2026rtpo,zhao2026branpo} require their own implemented, documented training runs. They are not existing rows of the quality table.

Deployment evaluation starts from task roots, since better local decisions under fixed $\mu$ need not remain better when the trained actor makes subsequent decisions. Report complete-workflow quality with completion and scoring coverage. Conditional quality on commonly scored tasks and all-task completion answer separate questions; missing quality judgments are not assigned zero. Independent training histories are required to estimate variation across training seeds.

\subsection{Construction and execution cost}
\label{app:construction_validation_plan}

A construction comparison lets each selection rule generate its own later frontiers from the same roots under the same total execution budget. Restricting alternatives to the original builder's observed candidates cannot measure these downstream consequences. Semantic grouping, ungrouped top-mass selection, and uniform selection should share proposal limits, continuation settings, tools, and evaluation. Report quality and completion together with all incurred costs.

Cost accounting includes initial tree construction and bank scoring, prefix execution/restoration, retrieval, background continuations, retries, failures, and evaluation. A proxy-trained action can still incur its full subsequent generation cost. Synchronous versus asynchronous comparisons hold collection and version rules fixed, and separate quality at a fixed execution budget from quality at a fixed wall-clock budget. Host-call overlap is a concurrency observation, not a GPU-utilization measurement or a counterfactual speedup. The existing runtime record supports the former observation only.

\paragraph{State and record integrity.}
Actor inputs contain only information available at the saved decision boundary. Later scripts, future artifacts, stored target actions, and evaluator explanations cannot enter an earlier prompt. Source admission filters by verified local execution success, so its checkpoint coverage and row multiplicity must remain visible. Predictions retain frozen-bank and exact action identities; outcome records retain media and evaluator versions. These identities distinguish historical evidence, newly executed outcomes, and reported benchmark scores.

\section{Actual Training Settings and Reward Definitions}
\label{app:manifest}

Table~\ref{tab:manifest} reports the settings of the training history for ReelBranch RL. They are read from the fully expanded launch configurations and frozen source, rather than inferred from current defaults. The initial run uses source revision \texttt{e0de4fa39965}; the continuation uses \texttt{f1740cd71bae}, which retains the same algorithm and reward configuration. Training starts from the original Qwen3.8-27B actor, without an additional supervised fine-tuning stage. Resumption after update 100 restores the actor, optimizer, and scheduler states; it is part of one training history, not a second independent seed.

\begin{table}[htbp]\centering
\caption{Recorded settings for the reported ReelBranch training history. Batch and minibatch sizes count source contexts before expansion into $K=5$ sampled actions.}
\label{tab:manifest}
\small
\begin{tabularx}{\linewidth}{>{\centering\arraybackslash}p{2.55cm}Y}
\toprule
Setting & Recorded value\\
\midrule
Actor and reference & Original Qwen3.8-27B initialization; reference weights remain frozen\\
Source collection & 1,781 source-action rows, 775 checkpoints, 15 trees; shuffled manifest rows\\
Sibling sampling & $K=5$; temperature 1.0, top-$p=1.0$, top-$k$ sampling disabled\\
Context limits & 92,160 prompt tokens, 10,240 response tokens, 102,400 total tokens\\
Optimizer & AdamW; learning rate $10^{-6}$; constant scheduler with configured warmup ratio 0.03; weight decay 0.01; $\beta=(0.9,0.999)$\\
Update sizes & Batch 48; PPO minibatch 24; one PPO epoch; gradient-norm cap 1.0\\
Local objective & GRPO with standard-deviation normalization; PPO clip 0.2; dual-clip constant 3.0; reference-KL coefficient 0.001 (\texttt{low\_var\_kl})\\
Delayed records & Maximum version lag $S=2$; factorized correction; engine-weight interval $[0.5,5.0]$ and lag-weight cap 2.0\\
Admission & At most 48 in-flight source contexts; admission chunks of 24; minimum 3 eligible retrieval candidates\\
Retrieval and bank & $K_{\mathrm{ret}}=3$; similarity-weighted subtree means; compatible rubrics scores; one frozen bank per group\\
Continuation & GPT-5.5 (\texttt{gpt-5.5}); fixed agent configuration; concurrency 2; no foreground wait for its new terminal score\\
Workflow & \texttt{idea-to-video-vimax}: reference-image generation, shot generation, media inspection and assembly through saved tool calls\\
Training reward & $0.2\,r_{\mathrm{format}}+0.8\,r_{\mathrm{rubrics}}$; rubrics scores normalized to $[0,1]$; fixed evaluation configuration within each group\\
Training resources & 48 H100 GPUs: 16 rollout, 24 actor-train, 4 actor-forward, 4 reference-forward; a separate 8-GPU scoring worker\\
Checkpoint saving & Every 10 configured trainer steps; reported update numbers are reconstructed from completed updates (Appendix~\ref{app:training_diagnostics})\\
\bottomrule
\end{tabularx}
\end{table}

\paragraph{Rubrics feedback and compatibility.}
Each successfully evaluated video receives a normalized rubrics score in $[0,1]$ under the recorded evaluation configuration. A leaf contributes only when its score is complete and matches the recorded media, schema, and scoring version. Scores from incompatible configurations are not pooled. Within each retrieved subtree, distinct compatible leaves determine $\bar q_{g,j}$; normalized similarities then form $\widehat q_g$ as in Section~\ref{sec:reuse}. Rubrics denotes the complete outcome-quality feedback supplied to training, separate from the benchmark aggregates reported in Table~\ref{tab:main}. The initial manifest contains 5,300 compatible seed scores and uses the recorded minimum-five-leaf source criterion. Neither this count nor the minimum-three-candidate admission rule implies that all sampled actions receive available feedback.

\paragraph{Evaluator interface and available metadata.}
The evaluator takes the completed terminal video associated with task $x$ and trajectory $\tau$ and returns a scalar $q_\ell\in[0,1]$. The outcome bank stores this normalized value together with its media and scoring identity; retrieval averages the stored values without fitting a new normalization to each sibling group. The scoring configuration determines the mapping to $[0,1]$. A missing, incomplete, or incompatible score is unavailable, rather than a numeric zero. A valid action without compatible scored leaves is masked; a malformed action instead has an exactly observed zero reward from validation (Section~\ref{sec:reuse}).

The retained run summaries do not provide a complete evaluator specification covering service revision, video-frame sampling, and the normalization mapping. The source revisions below identify the training run, not a reproducible evaluator release. Accordingly, the analysis in Appendix~\ref{app:theory} is conditional on a fixed evaluator and compatible observations; these identifiers alone do not calibrate its error bounds.

\paragraph{Which results use which configuration.}
ReelBranch RL and the retrieval sensitivity analysis use the main rubrics configuration described in Section~\ref{sec:reuse}. For the training run, the recorded source revisions are \texttt{e0de4fa39965} and \texttt{f1740cd71bae} (initial and resumed phases, respectively); the reward configuration is unchanged across resumption. These source identifiers provide run provenance, while leaf compatibility still requires matching the recorded evaluator metadata. The earlier cases and semantic-versus-uniform weighting analysis retain their historical rubrics configuration; the latter compares retrieved rubrics estimates before the common format offset and reward scaling. These records are analyzed under their original scoring definitions. Benchmark evaluation scores in Table~\ref{tab:main} are separate from the scalar feedback used for actor training.

\paragraph{Configuration boundaries.}
The continuation configuration leaves temperature and top-$p$ unset, so these are service defaults rather than measured fixed values. The recorded workflow and source revisions identify the tool interface, but do not pin every external image/video service deployment. These settings document the recorded training and execution configurations. Resource counts specify allocation, not measured GPU utilization or a speedup. End-to-end cost accounting and controlled comparator runs remain part of the prospective protocol in Appendix~\ref{app:evaluation}.

\section{Training Configuration and Diagnostics}
\label{app:training_diagnostics}

The reported ReelBranch training uses the format-plus-rubrics reward described in Section~\ref{sec:reuse}. This configuration is unchanged across the continuation after update 100, so the training diagnostics follow a consistent reward definition throughout the recorded history.

The training manifest contains 1,781 source-action rows at 775 distinct checkpoints from 15 trees. Several actions can share a checkpoint and its preceding history and asset references, providing a common context for local comparisons. New actions may still require downstream execution. The counts describe available training entries, not cache-hit rates or avoided tool calls.

The initial run records updates 1--100. The continuation logs counters 102--247, corresponding to actual updates 101--246; we subtract one from those counters and display the first 240 updates of the combined history. Every displayed update has a recorded value. The exponential moving average is initialized at update 1 and computed continuously across the resumption boundary, without replacing the raw measurements. The last complete saved checkpoint corresponds to update 238; updates 239--240 have recorded training metrics but no verified saved model.

\begin{figure}[htbp]
\centering
\includegraphics[width=\linewidth]{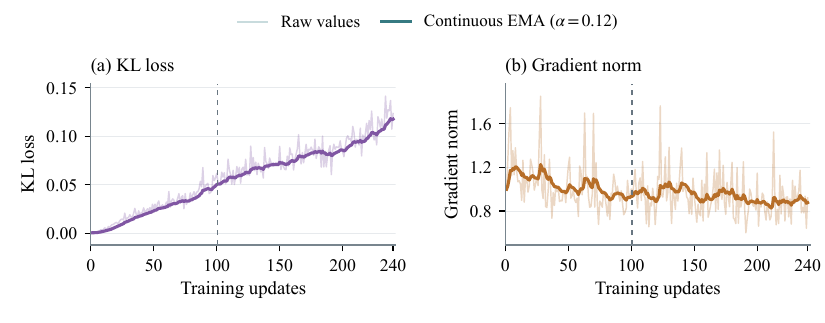}
\caption{KL loss increases while gradient norm is lower in later updates. Light lines show raw measurements and dark lines show continuous exponential moving averages ($\alpha=0.12$). The dashed line marks resumption after update 100; the horizontal axis counts completed optimizer updates.}
\label{fig:training-diagnostics}
\end{figure}

Figure~\ref{fig:training-diagnostics} shows the corresponding KL loss and gradient norm. KL loss increases over training, while gradient norm fluctuates around a lower level in later updates. These diagnostics describe this optimization trajectory; they do not by themselves establish convergence or generalization. All curves show a single training history, without an estimate of variation across independent seeds.

\clearpage
\subsection{Retrospective runtime observations}
\label{app:runtime_observations}

We examine the continuation run to determine whether the asynchronous stages in Section~\ref{sec:async} progressed concurrently in practice. The analysis uses existing logs and the source code frozen for that run, without additional training. The observation window spans 69.62 hours, from worker startup completion to weight synchronization after the last complete update. It contains 146 complete updates (101--246), with two training minibatch calls per update. The job subsequently failed before reaching its planned target; startup and the final incomplete update are outside this window.

We reconstruct each host-side batch-processing interval from its completion timestamp and recorded duration, using one fixed representative rank per role to avoid counting replicated logs multiple times. Overlap is the duration of the intersection of the two roles' interval unions, restricted to the observation window. Table~\ref{tab:runtime_observations} reports these measurements.

\begin{table}[htbp]\centering
\centering
\caption{Runtime observations from one historical continuation run. Percentages use the denominator stated in each row. Call intervals describe host-side execution, not GPU kernel activity.}
\label{tab:runtime_observations}
\small
\begin{tabularx}{\linewidth}{@{}Y>{\centering\arraybackslash}p{0.38\linewidth}@{}}
\toprule
Measurement & Observed value \\
\midrule
Training calls containing a scored-result writeback & 261/292 calls (89.4\%) \\
Scored-result writebacks within training calls & 1,204 events \\
Actor/reference forward overlap & 7.25 h; 57.4\% of actor-forward call time \\
Training/actor-forward overlap & 26.89 min; 5.59\% of training call time \\
Training-role pre-batch waiting & 61.61 h \\
\bottomrule
\end{tabularx}
\end{table}

The writeback events indicate that scored action groups continued to arrive while training calls were in progress. Actor-forward and reference-forward calls also overlapped on the same host, providing direct evidence of concurrent execution by the two roles. Training and actor-forward calls overlapped to a lesser extent. The writeback and training/actor-forward measurements align timestamps from different hosts, whose clock offsets were not independently calibrated; the actor/reference forward measurement does not have this cross-host timing uncertainty. A writeback records publication of a scored action group, and does not establish when a new video finished or whether the group was later consumed by the optimizer.

Waiting remained the dominant component of the training role's elapsed time. The recorded pre-batch interval includes data dispatch, polling, locks, and parameter-related waits, so it cannot be attributed entirely to external tool or reward latency. Neither this interval nor the host-call durations measure GPU utilization, and the timings retain any interference from background GPU-reservation processes. These observations support the concurrent operation of the implemented pipeline, but do not establish that it hides most execution latency. A matched synchronous run is still needed to quantify throughput gains, GPU-hour savings, or time-to-quality improvements.

\subsection{When can a group be ready before a video returns?}
\label{app:readiness}

Fix an action and its sibling group. Measure elapsed time from the action proposal. Compare two rules for the same group and continuation, assuming the group remains within the policy-version limit under both. Let $T_{\mathrm{RB}}$ and $T_{\mathrm{fresh}}$ denote the earliest times the group is eligible for training with bank feedback and with a required fresh terminal score for this action, respectively. These times exclude batch scheduling and optimization.

\paragraph{Readiness bound.}
Assume the action has usable bank feedback. Let $B$ be the first time all siblings have resolved reward availability and all required execution requests have been accepted. Let $F$ be the first time both forward passes and all remaining eligibility checks are complete. Write $L$ for the time until the assembled video returns and $V$ for the time until its score is available. If scoring requires the returned video, then
\[
T_{\mathrm{RB}}=\max\{B,F\},\qquad
T_{\mathrm{fresh}}\ge V\ge L,\qquad
T_{\mathrm{fresh}}-T_{\mathrm{RB}}\ge L-\max\{B,F\}.
\]

\begin{proof}
Section~\ref{sec:async} requires both sets of prerequisites. The later completion determines $T_{\mathrm{RB}}$, even if one stage starts after the other. The fresh-score rule must wait until at least $V$, regardless of when its other checks finish. Subtracting $T_{\mathrm{RB}}$ gives the bound.
\end{proof}

Thus $L>T_{\mathrm{RB}}$ suffices for earlier readiness. If the same forward pass finishes last at the same time under both rules, readiness is unchanged. Table~\ref{tab:horizon_audit}b measures only $L$. Its intervals share one endpoint and cannot be added to estimate time saved. Background execution still consumes resources.

\clearpage
\section{Additional Qualitative Examples}
\label{app:showcases}

\begin{figure}[htbp]
\centering
\includegraphics[width=.79\linewidth]{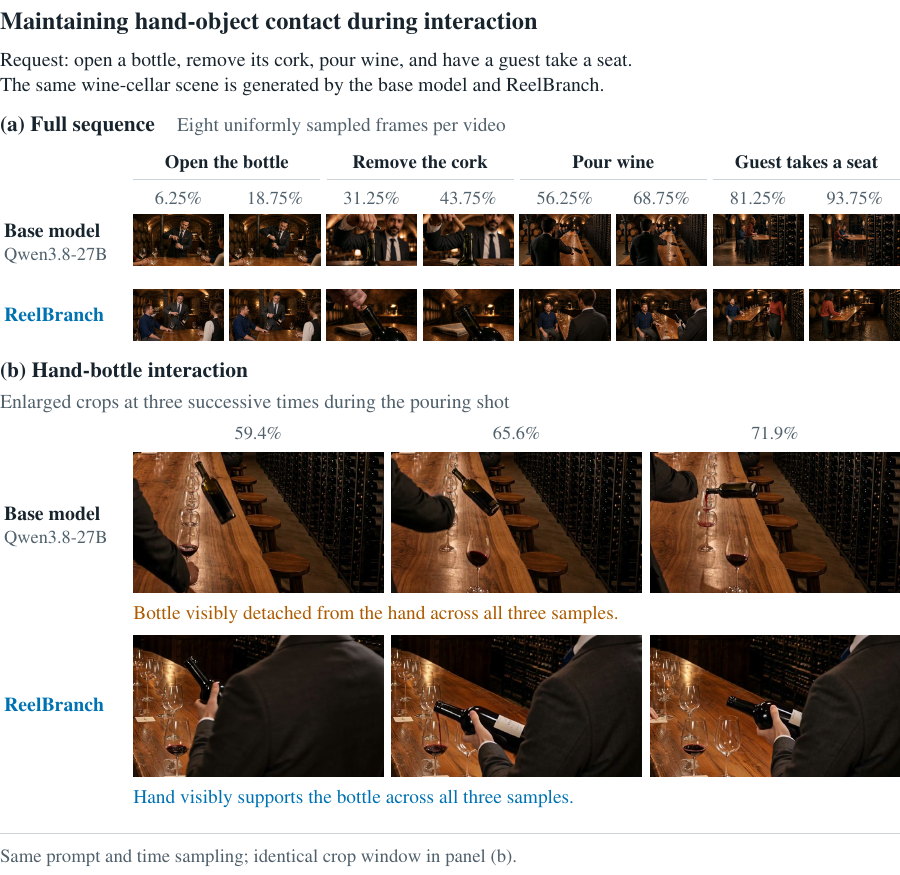}
\caption{Wine-tasting request. The eight uniformly sampled frames in each row give the full sequence. The three identically cropped pouring-shot frames are shown here without the comparison boxes added in main-paper Figure~\ref{fig:showcase-wine-contact}.}
\label{fig:supp-wine-contact}
\end{figure}

\paragraph{Sampling and provenance of the wine-tasting example.}
Figure~\ref{fig:supp-wine-contact} uses existing completed videos for ViMax-Bench request \texttt{vimax-021-s03-4clips} (manifest ordinal 50), comparing the original Qwen3.8-27B actor with ReelBranch RL. Panel (a) samples each video at $6.25\%,18.75\%,\ldots,93.75\%$ of its duration and retains the full field of view. Panel (b) uses three successive samples at $59.375\%,65.625\%$, and $71.875\%$. Every detail panel uses the same crop rectangle, $(x,y,w,h)=(600,300,640,360)$, measured from the top-left corner of the original $1280\times720$ frame. Frame pixels are only cropped and resized for display. The example was selected to inspect visible hand--object contact; it is not a random sample or a controlled ablation. The stage headings summarize the requested story and do not assert that every requested action is fully realized.

\begin{figure}[htbp]
\centering
\includegraphics[width=\linewidth]{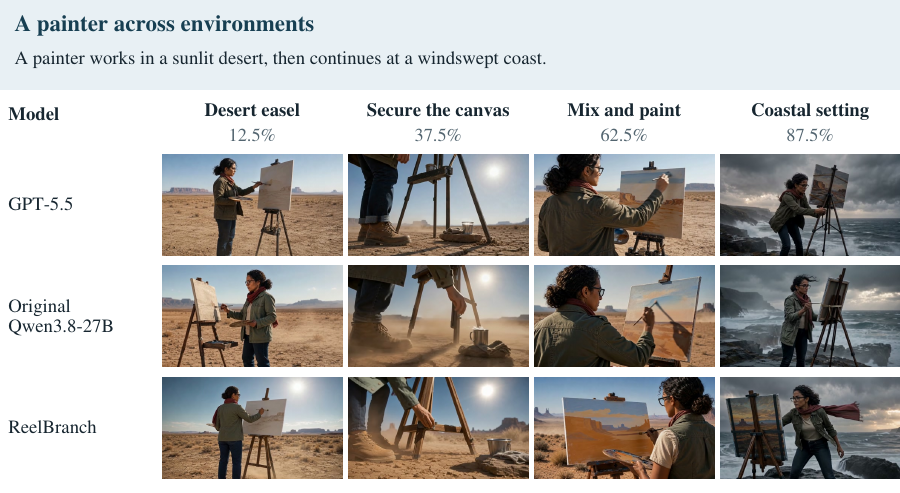}
\caption{A painter across environments. Rows show existing outputs from the same prompt, summarized above the images. Column headings indicate the requested actions; percentages indicate relative video time. Frames retain the full field of view.}
\label{fig:showcase-artist}
\end{figure}

\begin{figure}[htbp]
\centering
\includegraphics[width=\linewidth]{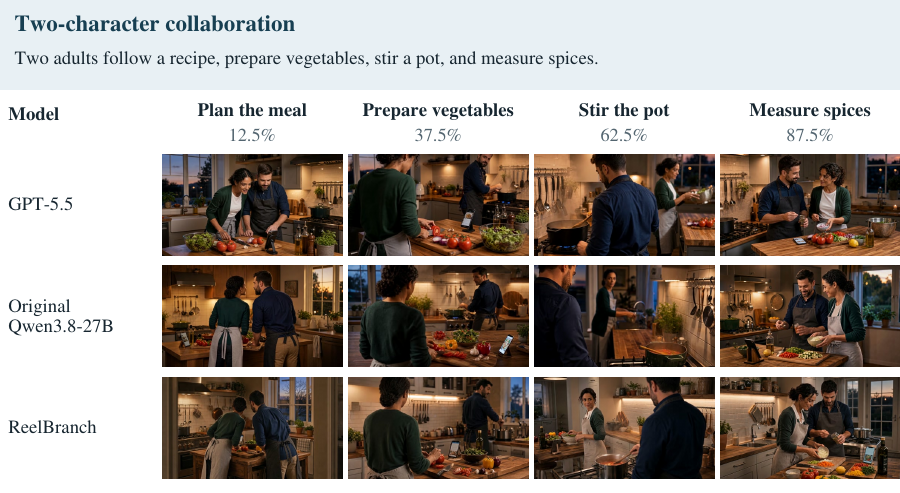}
\caption{Two-character collaboration. The prompt asks two adults to follow a recipe, prepare vegetables, stir a pot, and measure spices. Each row shows an existing completed video; column headings describe the requested sequence and percentages indicate relative video time. Frames retain the full field of view.}
\label{fig:showcase-cooking}
\end{figure}

\paragraph{Additional scenes.}
Figure~\ref{fig:showcase-artist} compares a painter across viewpoints and environments, and Figure~\ref{fig:showcase-cooking} shows two-character collaboration in a shared kitchen. Within each figure, all models share the same prompt, and frames are sampled at fixed relative times from the original completed videos. These examples illustrate appearance and composition rather than aggregate performance.

\clearpage
\section{Decision-Horizon Evidence and Evaluation Protocol}
\label{app:workflow_length}

\subsection{Operational definition and decision count}
\label{app:horizon_definition}

We characterize the horizon at the action granularity optimized by ReelBranch. Let $\mathcal U_{\mathrm{br}}$ be the six branchable tool classes in Table~\ref{tab:decision_tools}. For a recorded workflow $\tau$, define
\begin{equation}
H_{\mathrm{br}}(\tau)=\sum_{t=1}^{T_{\mathrm{call}}}
\mathbf{1}\{u_t\in\mathcal U_{\mathrm{br}}\text{ and call }t\text{ proposes a new argument action}\}.
\label{eq:decision_horizon}
\end{equation}
Each story or script argument object counts once, even when it contains multiple shots. A new repair proposal counts as another decision; polling, transport retries, and reattaching the same logical action do not. Camera-tree planning is recorded separately because it is not a branchable action in the training protocol. Thus $H_{\mathrm{br}}$ counts decisions at the declared training boundary, rather than every model response or every tool call. It is a realized horizon under a specified actor and workflow, not a lower bound on the number of decisions required by every possible implementation.

Table~\ref{tab:horizon_audit} audits one four-shot execution of \texttt{vimax-027-s02-4clips} by a historical ReelBranch RL checkpoint (Appendix~\ref{app:agent-trajectory}). All 43 calls returned successfully, though the subsequent training-row export failed. We use the archived events without rerunning generation or evaluation.

\begin{table}[htbp]
\centering
\caption{Case 061. Panel (a) classifies calls by the training boundary in Table~\ref{tab:decision_tools}. Panel (b) reports six selected intervals and summarizes all 26 decisions in the same execution.}
\label{tab:horizon_audit}
\small
\setlength{\tabcolsep}{6pt}
\begin{tabular}{@{}llrl@{}}
\multicolumn{4}{c}{\textit{(a) Tool calls by operation}}\\
\toprule
Role & Operation & Count & Call numbers\\
\midrule
Counted & Story and scene-script arguments & 2 & 2, 3\\
& Character reference-image generation & 9 & 5--13\\
& Shot reference selection & 4 & 14, 22, 30, 38\\
& Shot first-frame generation & 4 & 15, 23, 31, 39\\
& Auxiliary transition generation & 3 & 19, 27, 35\\
& Formal clip generation & 4 & 16, 24, 32, 40\\
\cmidrule(lr){2-4}
& \textbf{Branch decisions $H_{\mathrm{br}}$} & \textbf{26} & \\
\midrule
Excluded & Read workflow rules & 1 & 1\\
& Camera-tree validation & 1 & 4\\
& Status queries / waits & 7 & 17, 20, 25, 28, 33, 36, 41\\
& Boundary / anchor extraction & 7 & 18, 21, 26, 29, 34, 37, 42\\
& Final concatenation & 1 & 43\\
\cmidrule(lr){2-4}
& Excluded calls & 17 & \\
\midrule
& All recorded calls & 43 & 1--43\\
\bottomrule
\end{tabular}

\medskip
\begin{tabular*}{0.64\linewidth}{@{\extracolsep{\fill}}cccccccc@{}}
\multicolumn{8}{c}{\textit{(b) Minutes from proposal to video return}}\\
\toprule
Story & Script & \multicolumn{4}{c}{First-frame generation by shot} & \multicolumn{2}{c}{All 26 decisions}\\
\cmidrule(lr){3-6}\cmidrule(l){7-8}
Call 2 & Call 3 & Shot 0 & Shot 1 & Shot 2 & Shot 3 & Mean & Median\\
\midrule
41.53 & 40.83 & 34.62 & 24.57 & 14.31 & 4.24 & 27.55 & 34.12\\
\bottomrule
\end{tabular*}
\end{table}

\paragraph{Time from proposal to video return.}
After decision $h$, $H_{\mathrm{br}}-h$ branch decisions remain. For the story proposal, this count is 25. Let $t_h$ be the time of the model response proposing the arguments and $t_{\mathrm{end}}$ the time of the final concatenation result (call 43, event 222). With timestamps in seconds, $L_h=(t_{\mathrm{end}}-t_h)/60$ gives the interval in minutes. For 15 of 26 decisions (57.7\%), $L_h>30$. The trace records neither terminal scoring nor group readiness (Appendix~\ref{app:readiness}).

\paragraph{Reproducible audit.}
Run \texttt{python3 audit\_horizon.py} beside \texttt{agent\_trace\_case061.zip} in the arXiv source. The script verifies file hashes, matches calls to responses and results, checks the three anchor chains and writes decision labels to \texttt{horizon\_audit/}. For those decisions, use the \texttt{created\_at} fields in \texttt{calls.json} to compute $L_h$.

\clearpage
\subsection{Verified cross-shot dependencies}
\label{app:horizon_dependencies}

\begin{figure}[htbp]
\centering
\begin{tikzpicture}[x=1cm,y=1cm,>=Stealth,
 frame/.style={draw=ctblue,fill=ctblue!6,rounded corners=2pt,align=center,minimum width=2.35cm,minimum height=.85cm,font=\small},
 trans/.style={draw=ctgreen,fill=ctgreen!7,rounded corners=2pt,align=center,minimum width=2.35cm,minimum height=.85cm,font=\small},
 clip/.style={draw=gray!65,fill=gray!5,rounded corners=2pt,align=center,minimum width=2.35cm,minimum height=.85cm,font=\small},
 route/.style={->,draw=ctblue,line width=1.1pt},
 side/.style={->,draw=gray!65,line width=.7pt}]
\node[frame] (f0) at (0,0) {Shot 0 first frame\\call 15};
\node[frame] (f1) at (3.6,0) {Shot 1 first frame\\call 23};
\node[frame] (f2) at (7.2,0) {Shot 2 first frame\\call 31};
\node[frame] (f3) at (10.8,0) {Shot 3 first frame\\call 39};
\node[trans] (t1) at (1.8,1.8) {Transition $0\!\to\!1$\\call 19};
\node[trans] (t2) at (5.4,1.8) {Transition $1\!\to\!2$\\call 27};
\node[trans] (t3) at (9,1.8) {Transition $2\!\to\!3$\\call 35};
\node[clip] (v0) at (0,-1.7) {Formal clip 0\\call 16};
\node[clip] (v1) at (3.6,-1.7) {Formal clip 1\\call 24};
\node[clip] (v2) at (7.2,-1.7) {Formal clip 2\\call 32};
\node[frame] (v3) at (10.8,-1.7) {Formal clip 3\\call 40};
\draw[route] (f0.north) -- (t1.south west);
\draw[route] (t1.south east) -- node[pos=.5,left,font=\scriptsize,align=left] {anchor\\via 20--22} (f1.north);
\draw[route] (f1.north) -- (t2.south west);
\draw[route] (t2.south east) -- node[pos=.5,left,font=\scriptsize,align=left] {anchor\\via 28--30} (f2.north);
\draw[route] (f2.north) -- (t3.south west);
\draw[route] (t3.south east) -- node[pos=.5,left,font=\scriptsize,align=left] {anchor\\via 36--38} (f3.north);
\draw[side] (f0) -- (v0);
\draw[side] (f1) -- (v1);
\draw[side] (f2) -- (v2);
\draw[route] (f3) -- (v3);
\node[font=\small,align=center,text=ctblue] at (5.4,-2.65) {Highlighted path: 8 generation decisions across 4 shots};
\end{tikzpicture}
\caption{An asset-linked subgraph from the audited execution. Arrows follow recorded image/video IDs and submitted task IDs, rather than call adjacency. Each transition-to-frame arrow contracts a status return, anchor extraction, and reference selection, whose call numbers are shown. The highlighted path contains four first-frame decisions, three transition decisions, and the last formal-clip decision. Character-reference inputs and final concatenation are omitted.}
\label{fig:horizon_dependency}
\end{figure}
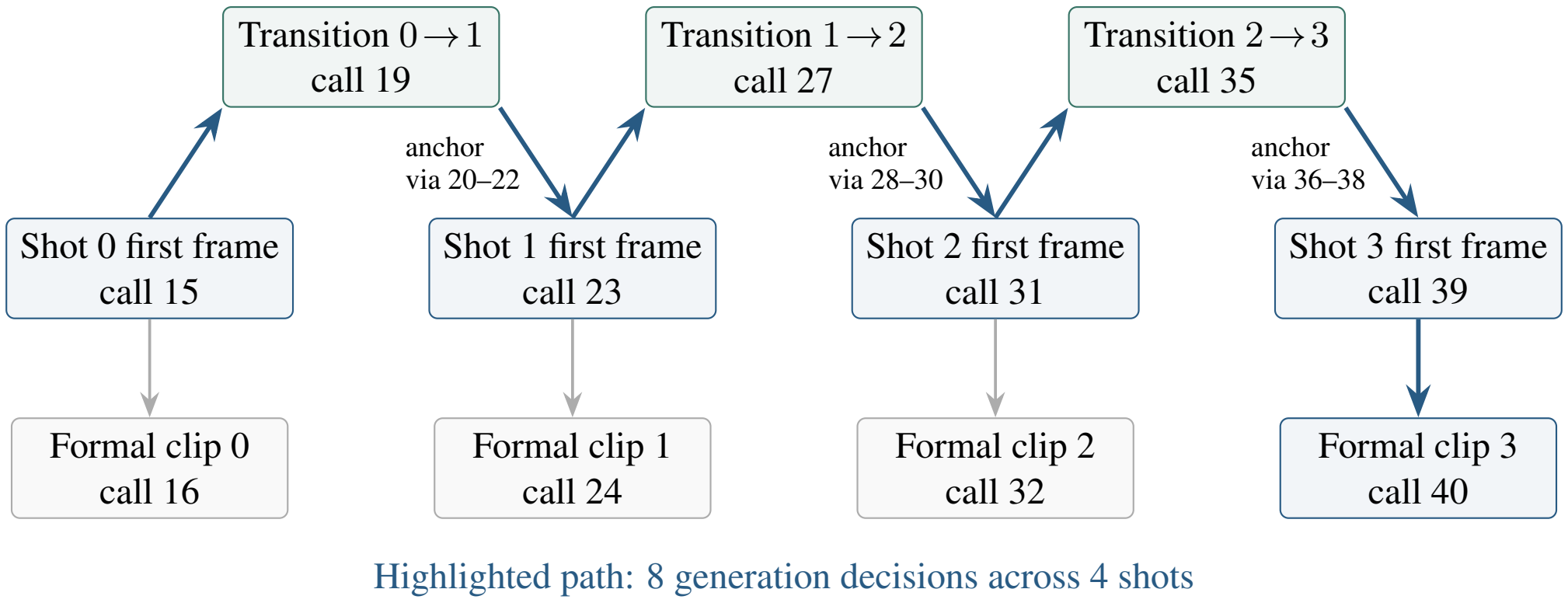

Serial execution alone does not establish a dependency chain: the workflow skill also serializes operations that could otherwise be independent. We therefore inspect exact asset and task identifiers. In the recorded execution, each child shot uses an anchor extracted from a transition generated from its parent shot's first frame. The anchor is both required by reference selection and present in the next first-frame generator's inputs. Figure~\ref{fig:horizon_dependency} shows this verified subgraph.

The highlighted path follows calls $15\to19\to23\to27\to31\to35\to39\to40$. These are eight generation decisions spanning all four shots, with three reference-selection decisions and the necessary status/extraction operations between them. This path is a verified witness of multi-shot dependence, not a claimed maximum depth of the complete workflow graph. The four formal clips are subsequently concatenated; auxiliary transitions are excluded from that concatenation. Asset identity establishes the recorded flow of information, but does not measure how much a changed early action would alter final quality.

\subsection{Scope and population-level evaluation}
\label{app:horizon_scope}

The current evidence establishes a realized 26-decision workflow and a cross-shot generation dependency path in one selected execution. It supports the long-horizon formulation through repeated argument decisions, carried-forward generated assets, and delayed final-video quality feedback. It does not estimate the typical horizon of the benchmark, a minimum task horizon, or a performance-scaling trend. The audited ViMax-Bench input manifest contains 80 requests: three specify three formal shots and 77 specify four. These requested shot counts cannot substitute for measured decision counts. A benchmark-wide decision-horizon distribution is not available in the current artifacts.

\paragraph{Population statistics and grouping.}
A population evaluation would fix a reference actor, workflow, tools, decoding settings, and budget, then report task counts and the median, quartiles, 90th percentile, and range of $H_{\mathrm{br}}$. Polls and repair proposals are reported separately. Failed or budget-truncated reference workflows form a separate group: early failure does not imply a short task. Define horizon groups from reference counts before inspecting quality and keep their task membership fixed across policies.

\paragraph{Performance and propagation tests.}
Within each group, compare the initial actor and a declared ReelBranch checkpoint under matched tools and budgets. Report completion, scoring coverage, quality on scored outputs, time, and total construction/generation/evaluation cost, including failures. Do not impute missing quality judgments as zero. Report group sizes and horizon ranges. Separately, stratify held-out checkpoints by remaining decisions and validate proxy rankings against fresh continuations (Appendix~\ref{app:evaluation}). Vary early actions under fixed continuation settings, with repeated runs, to measure downstream consistency and final-quality changes. These prospective comparisons would test horizon-dependent learning gains and early-action effects; the present trace establishes workflow structure.

\clearpage
\section{Recorded Reward-Estimation Cases}
\label{app:feedback_cases}

These cases reconstruct archived queries collected on September 23, 2026. Each group contains five actions at one source checkpoint and pending tool. The historical run used an earlier rubrics configuration, distinct from that of the main training run. Recorded candidate identities, leaf counts, similarities, and rewards support the calculations below; they do not establish fresh-video quality.

\subsection{From scored subtrees to scene-script feedback}

At a scene-script-validation checkpoint, three candidate subtrees contain 49, one, and one compatible scored leaves. Table~\ref{tab:subtree_case} shows their means and similarities for two actions. Equations~\ref{eq:cache_subtree_mean} and~\ref{eq:cache_performance} average within subtrees before weighting candidates, so 49 leaves do not automatically confer 49 times the weight.

\begin{table}[htbp]\centering
\centering
\small
\caption{Subtree size does not determine retrieval weight. In this recorded scene-script case, two actions assign nearly equal weights to all three candidates despite different absolute similarity scores. Values are rounded for display.}
\label{tab:subtree_case}
\begin{tabular}{cccccc}
\toprule
Candidate & \shortstack{Scored\\leaves} & \shortstack{Mean\\score} & \shortstack{Similarity\\$a_1$} & \shortstack{Similarity\\$a_2$} & Weight\\
\midrule
$j_1$ & 49 & 0.780306 & 0.280300 & 0.634323 & $\approx 1/3$\\
$j_2$ & 1 & 0.730000 & 0.280300 & 0.634323 & $\approx 1/3$\\
$j_3$ & 1 & 0.785000 & 0.280300 & 0.634323 & $\approx 1/3$\\
\bottomrule
\end{tabular}
\end{table}

The estimate is approximately $(0.780306+0.730000+0.785000)/3=0.765102$. The corresponding recorded training reward is approximately $0.812082$. Across all five actions, the returned rewards differ by less than $3\times10^{-9}$. This example verifies the two-stage aggregation, but also shows its limit: changing absolute similarity does not create a useful action preference when the normalized weights remain effectively unchanged. Different subtree scores alone are insufficient to separate the proposed actions.

\subsection{Failure case: one usable candidate removes the ranking signal}

At a reference-selection checkpoint, the frozen pool contains four candidates, two of which have stored scores. Each action retrieves three candidates, but only the same single candidate has a usable score within its selected set. The other scored pool candidate is not among that action's retrieved alternatives. Thus, a pool with multiple scored candidates can still yield only one usable candidate after retrieval and availability filtering.

\begin{table}[htbp]\centering
\centering
\small
\caption{Different similarities produce identical feedback when only one retrieved candidate has a usable score. All five actions in this reference-selection group have valid format. The scored candidate's subtree mean is 0.86.}
\label{tab:single_candidate_case}
\begin{tabular}{ccccc}
\toprule
Action & Similarity & Normalized weight & $\widehat q$ & Training reward\\
\midrule
$a_1$ & 0.209169 & 1 & 0.86 & 0.888\\
$a_2$ & 0.064070 & 1 & 0.86 & 0.888\\
$a_3$ & 0.048948 & 1 & 0.86 & 0.888\\
$a_4$ & 0.272959 & 1 & 0.86 & 0.888\\
$a_5$ & 0.087137 & 1 & 0.86 & 0.888\\
\bottomrule
\end{tabular}
\end{table}

For positive similarity $s$, Equation~\ref{eq:cache_performance} reduces to $\widehat q=(s\cdot0.86)/s=0.86$. All five rewards are $0.888$, giving mathematically centered advantages of zero. Feedback is available but does not rank the actions; equal estimates do not establish equal video quality. Adding leaves to this candidate alone cannot remove the normalization effect.

The archived summaries do not pair these actions with independently scored new continuations. The validation protocol in Appendix~\ref{app:evaluation} addresses this remaining gap.

\clearpage
\section{Offline Mechanism Analysis}
\label{app:offline_mechanisms}

This analysis reuses archived reward-query journals. All alternatives are recomputed on fixed records; no policy is retrained, no new video is generated, and no new evaluator is called. Source-file hashes, exact journal byte ranges, and per-group calculations are retained with the analysis artifacts.

\begin{figure}[htbp]
\centering
\includegraphics[width=0.75\linewidth]{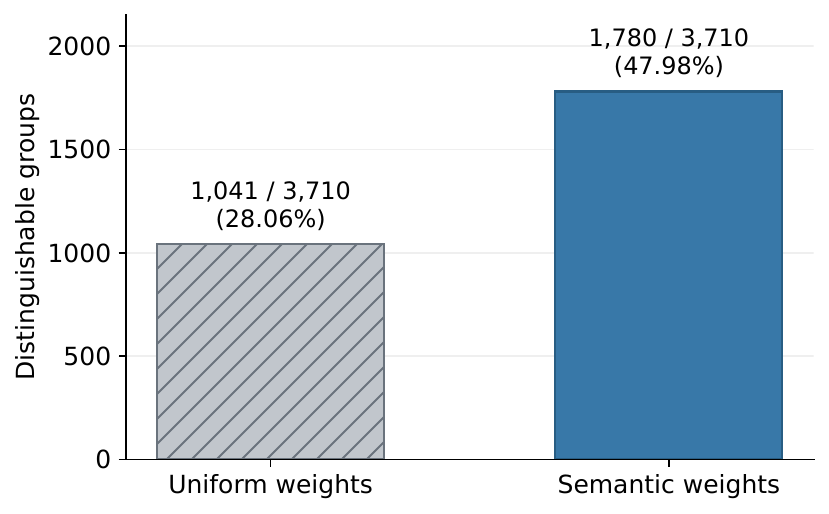}
\caption{Semantic weighting distinguishes more groups on fixed historical queries. Bars count groups whose historical rubrics-score spread reaches $10^{-4}$, holding retrieved candidates and scores fixed. The comparison measures feedback discrimination, not ordering accuracy or video quality.}
\label{fig:mechanism-evidence}
\end{figure}

\subsection{Feedback discrimination with fixed retrieved candidates}

We read the exact archived byte prefixes of 11 reward journals from September 23, 2026. They contain 20,603 valid queries with available historical rubrics estimates. The group analysis includes 3,710 complete five-action groups, each with one source context and one nonempty reward-bank snapshot identity. Group membership is checked against the unfiltered journals, so a group cannot become complete by dropping a failed sibling. This population consists of recorded queries, including requests that may not have reached the optimizer.

For action $a$, retain its scored candidate set $\mathcal J(a)$ and each stored subtree mean $\bar R_j$. Recompute only the aggregation weights:
\begin{equation}
\widehat q_{\rm sem}(a)=\sum_{j\in\mathcal J(a)}w_j(a)\bar R_j,
\qquad
\widehat q_{\rm uni}(a)=\frac{1}{|\mathcal J(a)|}
\sum_{j\in\mathcal J(a)}\bar R_j.
\label{eq:offline_reweight}
\end{equation}
The first expression uses the recorded normalized semantic weights; all reconstructed estimates match their logged values within $10^{-10}$. This isolates weighting conditional on the historical retrieval results, rather than testing a different retriever. We analyze the historical rubrics estimate before the common format offset and reward scaling. Its scoring configuration differs from that in Appendix~\ref{app:training_diagnostics}.

For group $g$, define spread as $\Delta_g=\max_{a\in g}\widehat q(a)-\min_{a\in g}\widehat q(a)$ and call it distinguishable at threshold $\epsilon$ when $\Delta_g\ge\epsilon$. Table~\ref{tab:feedback_thresholds} reports sensitivity to this threshold. At $10^{-4}$, semantic weights make 739 additional groups distinguishable and remove none. At larger thresholds, a small number of groups lose distinction, so the effect is not uniformly positive for every group.

\begin{table}[htbp]\centering
\centering
\small
\caption{Threshold sensitivity over the same 3,710 complete groups. Gained and Lost count transitions relative to uniform weighting. A change in spread is not a measurement of ordering accuracy.}
\label{tab:feedback_thresholds}
\begin{tabular}{ccccc}
\toprule
Threshold $\epsilon$ & Uniform & Semantic & Gained & Lost\\
\midrule
$10^{-8}$ & 1,041 & 1,818 & 777 & 0\\
$10^{-6}$ & 1,041 & 1,808 & 767 & 0\\
$10^{-4}$ & 1,041 & 1,780 & 739 & 0\\
$10^{-3}$ & 1,034 & 1,687 & 655 & 2\\
$10^{-2}$ & 969 & 1,274 & 314 & 9\\
\bottomrule
\end{tabular}
\end{table}

Across all available queries, 8,906 of 20,603 estimates change by more than $10^{-6}$. The mean absolute change is $0.002169$, the median is zero, and the 95th percentile is $0.011672$. Many queries therefore remain unchanged. Without independently evaluated continuations for these proposed actions, increased spread could reflect useful discrimination or estimation noise. These records establish neither more accurate credit assignment nor a resulting improvement in deployment quality.

\subsection{Illustrative feedback case}

\begin{figure}[htbp]
\centering
\includegraphics[width=0.75\linewidth]{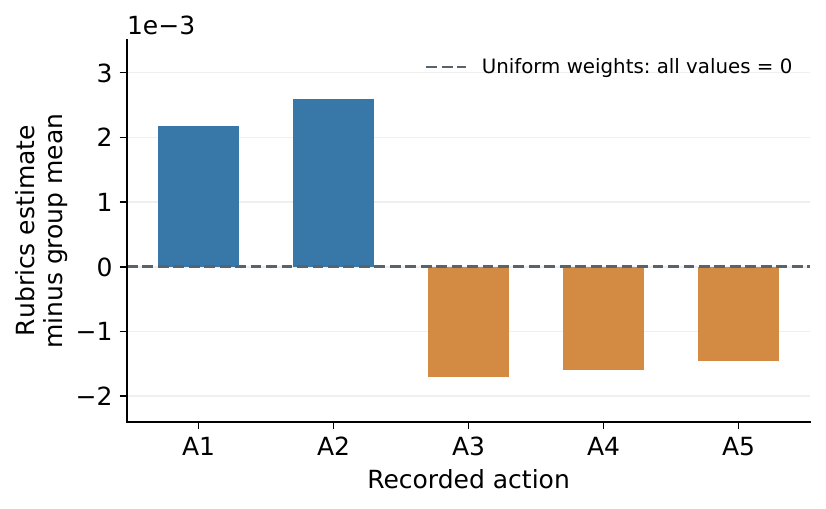}
\caption{Five recorded actions retrieve the same two scored candidates but assign them different semantic weights. Historical rubrics estimates are centered within the group for display; they are not the full optimization advantage.}
\label{fig:mechanism-cases}
\end{figure}

Figure~\ref{fig:mechanism-cases} illustrates how semantic weighting separates actions that retrieve the same candidates.

The feedback example is the median-effect group among the 1,774 complete groups whose maximum absolute estimate change exceeds $10^{-6}$, ordered by that maximum. All five actions retrieve the same two candidates, with subtree means $0.8566667$ and $0.845$. Uniform weighting gives $0.850833$ to every action. Semantic weighting gives $0.854649$, $0.855058$, $0.850764$, $0.850881$, and $0.851012$, respectively, producing a spread of $0.004294$. Thus, differing weights can separate actions even when their retrieved candidate identities coincide. The normalization failures in Appendix~\ref{app:feedback_cases} describe the complementary case where this mechanism supplies little or no distinction.

\clearpage
\section{Evaluation Metrics and Dimension Profiles}
\label{app:additional_backbones} Table~\ref{tab:open_vbench} provides the six VBench dimensions underlying the VBench (6D) scores in Table~\ref{tab:main}. \textcolor{ctgreen}{\textbf{Green bold}} values mark ReelBranch RL's column-leading scores.

\subsection{VBench (6D)}

\begin{table}[htbp]\centering
\caption{VBench dimension profiles (0--100) and their six-dimension mean, matching the VBench (6D) column in Table~\ref{tab:main}.}
\label{tab:open_vbench}
\centering
\footnotesize
\setlength{\tabcolsep}{3pt}
\begin{tabularx}{\linewidth}{@{}Yccccccc@{}}
\toprule
Model & \shortstack{Subject\\consist.} & \shortstack{Backgr.\\consist.} & \shortstack{Motion\\smooth.} & Dynamic & Aesthetic & Imaging & \shortstack{6D\\mean}\\
\midrule
GPT-5.5 & 92.77 & 91.87 & 95.32 & 38.20 & 57.85 & 70.33 & 74.39\\
GPT-6 Astra & 94.18 & 94.87 & 98.38 & 42.64 & 62.12 & 70.83 & 77.17\\
Qwen3.8-27B & 90.82 & 90.33 & 94.26 & 42.44 & 57.96 & 66.33 & 73.69\\
Qwen3.5-122B-A10B & 95.85 & 95.72 & 98.29 & 39.00 & 62.19 & 71.11 & 77.03\\
DeepSeek-V4.1-Flash & 95.15 & 94.74 & 98.13 & 39.17 & 59.37 & 69.62 & 76.03\\
Kimi-K3 & 96.23 & 95.33 & 99.13 & 35.00 & 63.68 & 71.71 & 76.85\\
Kimi-K2.6 & 96.42 & 96.30 & 99.20 & 35.00 & 63.47 & 71.90 & 77.05\\
Qwen3.8-Flash-Next & 91.02 & 90.62 & 94.91 & 53.88 & 61.38 & 66.11 & 76.32\\

\midrule
\textbf{ReelBranch RL} & \textcolor{ctgreen}{\textbf{96.43}} & 96.01 & \textcolor{ctgreen}{\textbf{99.46}} & 42.98 & 63.19 & \textcolor{ctgreen}{\textbf{71.93}} & \textcolor{ctgreen}{\textbf{78.33}}\\
\bottomrule
\end{tabularx}
\par\smallskip
\raggedright\scriptsize
$\mathrm{VBench\ (6D)}=\frac{1}{6}\sum_{d=1}^{6}s_d$. This study-specific mean is distinct from the official VBench Total. Final values are rounded to two decimals.
\end{table}

\paragraph{ViMax-Bench.}
Here, ViMax-Bench labels our local 80-request evaluation set. The original benchmark~\citep{huang2026vimax} contains 35 stories and evaluates videos using automatic ViCLIP consistency metrics and pairwise human preferences. Table~\ref{tab:main} instead reports this study's video-judge aggregate on a 0--100 scale. The retained artifacts do not establish a complete mapping from the original stories to the local requests or a complete judge configuration, so we do not claim equivalence to the original evaluation protocol. These evaluation scores are separate from the training feedback described in Section~\ref{sec:reuse}.

\begingroup
\small
\paragraph{Evaluation completion.}
All nine configurations reported in Table~\ref{tab:main} completed their evaluation tasks, giving a completion rate of 100\%. Scores are aggregated directly without a completion-rate multiplier. Completion counts generated outputs; it does not establish the number of valid scores for each metric.

\paragraph{Evaluation provenance.}
The evaluation task sets are our VBench subset and ViMax-Bench (80 requests). The retained summaries do not identify the checkpoint used for the updated ReelBranch RL row, establish task-level separation from the 15 training trees, or provide per-model valid-score counts and a common evaluator version across all nine configurations. The saved update 238 in Appendix~\ref{app:training_diagnostics} identifies a training checkpoint; its correspondence to Table~\ref{tab:main} is not established. We therefore interpret the table as reported configuration-level score differences, without claiming a matched-protocol causal effect or verified held-out generalization.

\paragraph{Native model settings.}
Qwen3.5-122B-A10B and DeepSeek-V4.1-Flash retain their reasoning and tool templates, with 131,072 context tokens (98,304 input and 32,768 output) and generation concurrency four. Qwen uses native BF16, thinking enabled, temperature 0.6, top-$p$ 0.95, and top-$k$ 20. DeepSeek uses released MXFP4 expert and MXFP8 dense weights, thinking at effort 100, temperature 1.0, and top-$p$ 0.95. These model-specific settings make this a configuration comparison rather than a matched-precision or matched-decoding ablation.

Kimi-K3 uses MXFP4 weights/MXFP8 activations, maximum reasoning effort, and temperature/top-$p$ 1.0/1.0. Kimi-K2.6 uses INT4 weights/BF16 activations, thinking enabled, and temperature/top-$p$ 1.0/0.95. Qwen3.8-Flash-Next uses BF16, non-thinking, temperature 0.7, top-$p$ 0.8, top-$k$ 20, and presence penalty 1.5. All three share the context and concurrency budgets above and Gemini-3.5-Flash calibrated-v3 scoring.
\par\endgroup

\clearpage
\section{Offline Hyperparameter Sensitivity}
\label{app:hyperparameter_sensitivity}

We examine how retrieval count changes feedback availability and values on fixed historical evidence. Table~\ref{tab:retrieval_sensitivity} reports the paired changes; Table~\ref{tab:retrieval_sensitivity_ties} diagnoses candidate counts and ties in that same comparison. No new continuations, video scores, or actor updates are produced.

\subsection{Retrieval count with a common CPU ranking}

The retrieval cohort contains 305 unique actions from 64 archived groups, retaining each group's original context and frozen reward bank. Groups were selected by a fixed hash ordering from bounded log prefixes, without selecting on sensitivity outcomes. A unique action is identified within its group by its serialized action hash and receives weight one. The 64 groups originally contained 320 logged calls, but deduplicated request records do not establish every repeated call's action identity. We therefore define a separate unique-action cohort; its means do not reproduce historical call-frequency weighting. All four settings, including the new $K_{\mathrm{ret}}=3$ baseline, use this same cohort and computation environment. This cohort is analyzed using its recorded candidate pools. Their counts are not constrained retrospectively to the minimum-three-candidate setting reported for the main training run. The available cohort description does not establish the correspondence between that admission check and these archived pools; the sensitivity results should therefore be read as a fixed-bank analysis, not as a measurement of the main run's admission behavior.

We compute one full ranking per action with BGE-reranker-v2-m3 (revision \texttt{953dc6}), FP32 CPU inference, a 512-token limit, and sigmoid scores. The environment uses PyTorch 2.10.0+cpu, Transformers revision \texttt{cc7ab9be}, 16 intra-operation threads, and one inter-operation thread. Candidates follow the original ordering by descending similarity and then checkpoint identifier. We take each $K_{\mathrm{ret}}$ prefix before filtering missing scores, with no replacement candidates or zero imputation. Original score-completeness requirements, schema/profile compatibility, leaf aggregation, and exact-match handling are retained.

$R$ denotes the scalar training reward in Equation~\ref{eq:training_reward}; all actions in this cohort pass argument validation (Appendix~\ref{app:training_diagnostics}). Table~\ref{tab:retrieval_sensitivity} reports each setting's own valid-set reward mean. The available counts are 305, 298, 303, and 305 for $K_{\mathrm{ret}}=3,1,2,5$, respectively. Reward differences $\Delta R=R_K-R_3$ are computed only for the same actions available under both settings, so they need not equal the difference between the displayed marginal means.

\begin{table}[htbp]\centering
\caption{Retrieval sensitivity on 305 unique actions. Means describe retrieved feedback, excluding unavailable estimates. Paired changes use the new CPU $K_{\mathrm{ret}}=3$ reference, not independently observed action quality.}
\label{tab:retrieval_sensitivity}
\centering
\small
\setlength{\tabcolsep}{4pt}
\begin{tabularx}{\linewidth}{@{}YYYYY@{}}
\toprule
$K_{\mathrm{ret}}$ & \shortstack{Available\\(\%)} & $\bar R$ & $\overline{\Delta R}$ & $\overline{|\Delta R|}$\\
\midrule
3 & 100.00 & 0.84698 & +0.00000 & 0.00000\\
1 & 97.70 & 0.84288 & -0.00325 & 0.02087\\
2 & 99.34 & 0.84746 & +0.00056 & 0.00932\\
5 & 100.00 & 0.84598 & -0.00100 & 0.00367\\
\bottomrule
\end{tabularx}
\end{table}

Increasing $K_{\mathrm{ret}}$ from $3$ to $5$ changes the retrieved set for only 95 actions, because many banks have fewer candidates. Its mean absolute reward change is 0.00367, compared with 0.02087 for $K_{\mathrm{ret}}=1$, which also loses feedback for seven actions. The small $3$-to-$5$ change therefore partly reflects limited opportunity to add candidates. Here $K_{\mathrm{ret}}=3$ is a numerical reference, not a ground-truth target: closeness to it does not establish accuracy, and a higher mean feedback value does not establish better videos. Independent outcomes are required to test either interpretation.

\begin{table}[htbp]\centering
\caption{Diagnostics for Table~\ref{tab:retrieval_sensitivity}, before score-availability filtering. Boundary statistics apply only to actions with a $(K+1)$-th candidate; near ties include exact ties.}
\label{tab:retrieval_sensitivity_ties}
\centering
\small
\setlength{\tabcolsep}{5pt}
\begin{tabularx}{\linewidth}{@{}Yccccc@{}}
\toprule
$K_{\mathrm{ret}}$ & \shortstack{Mean actual\\retrieved} & \shortstack{Sets changed\\vs. $K=3$} & \shortstack{Exact\\ties} & \shortstack{Gap\\$\leq10^{-6}$} & \shortstack{Actions with\\$>K$ candidates}\\
\midrule
3 & 2.7836 & 0 & 29 & 29 & 95\\
1 & 1.0000 & 286 & 75 & 81 & 286\\
2 & 1.9377 & 258 & 65 & 71 & 258\\
5 & 3.2590 & 95 & 11 & 11 & 40\\
\bottomrule
\end{tabularx}
\end{table}

Table~\ref{tab:retrieval_sensitivity_ties} exposes limited candidate counts and boundary ties, which follow the fixed identifier rule. Independent checks verified all 305 rankings and 1,220 aggregates, including identities, aggregation, unavailable feedback, and summaries. The four settings reuse the same 305 actions within 64 groups; the 1,220 rows are not independent samples. This single pass does not measure variation across fresh continuations or training seeds.

\section{Recorded Agent Execution Trajectory}
\label{app:agent-trajectory}

\paragraph{Workflow skill and actor decisions.}
The first tool call in this recorded attempt reads the \texttt{idea-to-video-vimax} skill. Table~\ref{tab:vimax-skill-rules} summarizes its prescribed inference procedure. Within these rules, the actor supplies the story, scene and shot descriptions, camera dependencies, reference candidates, and tool arguments. The planning validators check types and references deterministically; they do not invoke a second LLM to develop the plan. The skill therefore specifies the workflow, while the trajectory records the actor's task-specific decisions and their tool results.

\begin{table}[!ht]\centering
\caption{Core rules of the workflow skill read by the recorded actor. These are supplied execution constraints, not evidence that RL learned the workflow. The complete skill text is retained in the first tool result of the companion trajectory.}
\label{tab:vimax-skill-rules}
\centering
\small
\begingroup
\renewcommand{\arraystretch}{1.12}
\begin{tabularx}{\linewidth}{@{}>{\centering\arraybackslash}p{0.19\linewidth}Y@{}}
\toprule
Stage & Prescribed behavior\\
\midrule
Execution & Use the same main agent and thread, with one tool call per model turn. Execute character, camera, frame, and video operations serially.\\
Story and planning & Preserve the requested duration and scene/shot counts. Develop a Story, typed Scene Scripts, and one Camera Tree per scene; require all structural validations to succeed before media generation.\\
Character assets & Generate separate front, side, and back views for each character requiring portraits, using a shared visual style. Condition later views on earlier ones and reuse the same assets across scenes.\\
Cross-camera continuity & Start from the parent shot's generated first frame within the same scene. Generate an auxiliary transition and extract the first frame of its second detected scene, or the last valid frame if no cut is detected. Require this anchor during reference selection for the child camera's first frame.\\
Formal shot generation & Prepare the first frame and, for medium or large variation, a separate end frame. Submit the formal clip, wait for the same task to succeed, and then extract and record its boundary frames.\\
Final assembly & Concatenate only formal clips in the validated global shot order; exclude auxiliary transitions. Return the formal clip directly for a single-shot request.\\
Recovery & Reuse validated state and recorded assets, matching scene-local shot and camera identifiers. Query an existing task identifier instead of resubmitting. Stop for manual verification if submission returns no valid task identifier.\\
\bottomrule
\end{tabularx}
\endgroup
\end{table}

These rules describe the skill version observed in this attempt. They distinguish the inference-time camera dependency structure from the training search tree and do not, by themselves, establish an RL improvement.

\clearpage

\begin{figure}[p]
\centering
\includegraphics[width=\linewidth,height=0.87\textheight,keepaspectratio]{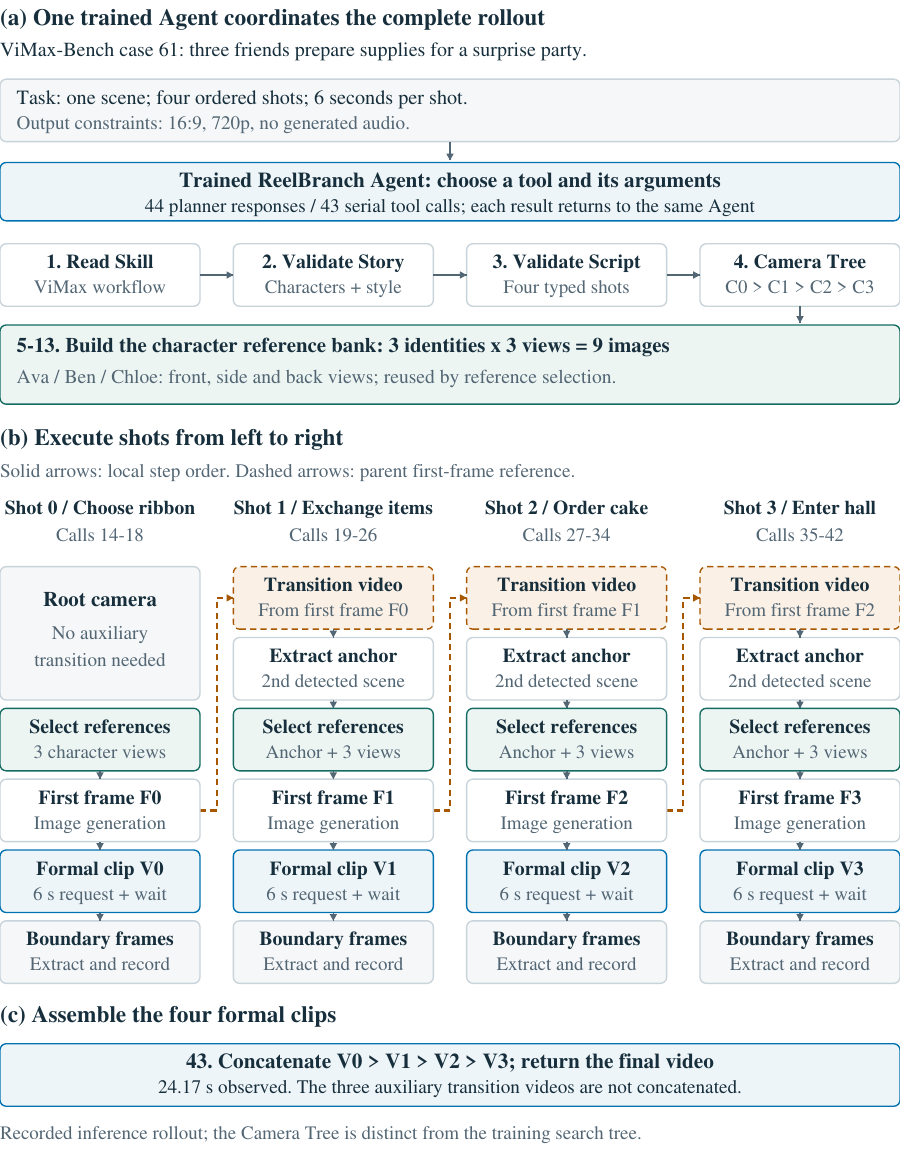}
\caption{A trained ReelBranch RL actor coordinates four shots through explicit asset references in one recorded ViMax-Bench execution. (a) Planning validation and nine character views. (b) The four shot pipelines, with dashed arrows linking each parent generated first frame to the next auxiliary transition. The transition's second detected scene provides the next anchor. (c) Only the four formal clips are concatenated. Numbers indicate serial tool-call order. The diagram shows inference-time camera dependencies; the subsequent training-row export fails as described in Appendix~\ref{app:agent-trajectory}.}
\label{fig:agent-trace-case61}
\end{figure}

\paragraph{Task and recorded decisions.}
We reconstruct a single historical attempt for ViMax-Bench request \texttt{vimax-027-s02-4clips} (manifest ordinal 61), in which three friends prepare supplies for a surprise party. The actor is ReelBranch RL. The request specifies four ordered six-second shots in one local scene, at 720p and 16:9 without generated audio. The record contains 44 model responses and 43 serial tool calls, with each tool result returned to the same actor. Table~\ref{tab:agent-trace-phases} maps the complete call order to the stages in Figure~\ref{fig:agent-trace-case61}.

\begin{table}[htbp]\centering
\caption{Complete call order for the recorded case. Ranges are inclusive; each numbered call has a corresponding recorded tool result.}
\label{tab:agent-trace-phases}
\centering
\small
\begin{tabularx}{\linewidth}{@{}cY@{}}
\toprule
Calls & Recorded operation\\
\midrule
1 & Read the ViMax workflow skill.\\
2--4 & Validate the story, four-shot script, and camera dependencies.\\
5--13 & Generate front, side, and back reference views for three characters.\\
14--18 & Shot 0: select references, generate a first frame, submit and wait for the formal clip, and extract boundary frames.\\
19--26 & Shot 1: generate and wait for an auxiliary transition, extract an anchor, then select references, generate the first frame and formal clip, wait, and extract boundary frames.\\
27--34 & Shot 2: repeat the eight operations with the preceding shot's first frame.\\
35--42 & Shot 3: repeat the eight operations with the preceding shot's first frame.\\
43 & Concatenate the four formal clips in order and return the video.\\
\bottomrule
\end{tabularx}
\end{table}

\paragraph{Asset lineage and result.}
Exact asset identifiers show that each auxiliary transition takes the preceding shot's generated first frame. The first frame of the transition video's second detected scene then becomes a required anchor for the next shot, together with three selected character views. Boundary frames are extracted and recorded after every formal clip, but they are not the inputs to these three transitions. The final concatenation uses only the four formal clips and returns a 24.166667-second video. All 43 tool returns record success. The subsequent training-row export fails when aligning an earlier story-validation call to a resumable checkpoint (producer exit 1); video availability therefore does not imply successful completion of that export. This selected inference trajectory illustrates tool coordination and reference transfer, without establishing a controlled RL gain or a training-cache benefit. Its Camera Tree describes camera dependencies and is distinct from the training search tree.

\paragraph{Companion trajectory record.}
The ancillary archive \texttt{agent\_trace\_case061.zip}, distributed with the arXiv source alongside \texttt{audit\_horizon.py} and a README, contains a searchable HTML viewer, a JSON event export, paired call/result records, a CSV call index, exact asset-lineage metadata, and file hashes. It retains the initial task prompt and 182 events: 44 model responses, 44 usage records, 43 tool calls, 43 tool results, and eight model-text records. The source database contains 226 events; the 44 cumulative request contexts omitted from the export remain in the source archive. Internal paths and network addresses are replaced by stable placeholders, and credential-shaped fields are redacted. Original event order, timestamps, asset identifiers, and the post-execution failure are preserved. The artifact documents recorded execution; it does not package model weights, media binaries, checkpoint databases, or live provider access for replay.

\clearpage
\clearpage

\newtheorem{rbprop}{Proposition}[section]
\newtheorem{rbcor}[rbprop]{Corollary}
\newtheorem{rblem}[rbprop]{Lemma}

\clearpage
\section{Conditional Guarantees for Reward Estimation and Frontier Compression}
\label{app:theory}

This appendix analyzes reward estimation, local advantages, and frontier construction in Sections~\ref{sec:reuse},~\ref{sec:siblings}, and~\ref{sec:build}. The results separate approximation error, observation noise, and discarded proposal mass. They concern a fixed continuation and evaluator; the local policy-gradient reference is given in Appendix~\ref{app:credit}.

\subsection{Deterministic source of feedback differences}
\label{app:feedback_mechanism}

Fix one checkpoint, tool, and bank snapshot, and two actions $a,b$ with available rubrics estimates. Index the union $\mathcal J$ of their retained scored candidates and let $z_j=\bar q_{g,j}$ be the fixed rubrics mean of candidate $j$. Extend each normalized weight vector by zero for candidates it does not retain. Both vectors are nonnegative and sum to one. Equation~\ref{eq:cache_performance} gives
\begin{align}
\widehat q_g(c,a)-\widehat q_g(c,b)
&=(w(a)-w(b))^\top z,\label{eq:feedback_difference_supp}\\
\left|\widehat q_g(c,a)-\widehat q_g(c,b)\right|
&\leq\frac{\max_{j\in\mathcal J}z_j-\min_{j\in\mathcal J}z_j}{2}
\left\|w(a)-w(b)\right\|_1.\label{eq:feedback_range_bound}
\end{align}
The identity follows by expanding the two weighted means. For the bound, let $d=w(a)-w(b)$ and $m=(\max_jz_j+\min_jz_j)/2$. Because $\sum_jd_j=0$, $d^\top z=d^\top(z-m\mathbf 1)$; the triangle inequality and $\|z-m\mathbf 1\|_\infty=(\max_jz_j-\min_jz_j)/2$ give the result.

Identical normalized weights, a shared sole retained candidate, or constant values on the union therefore force a tie. Different weights and nonconstant values are necessary but not sufficient for a nonzero difference: their inner product can still vanish. Multiplying all similarities for one action by the same positive constant preserves its normalized weights if its retained set is unchanged. Absolute similarity changes alone therefore need not change feedback. The same identity applies under the original score definition to the historical rubrics estimates analyzed in Appendices~\ref{app:feedback_cases} and~\ref{app:offline_mechanisms}.

These statements hold for the observed bank without a value-smoothness or independence assumption. They explain feedback separation and degeneracy, not agreement with fresh action quality. The following results address that agreement under explicit assumptions on approximation and selection error.

\subsection{Reward-estimation error}
\label{app:theory_reward}

Fix a checkpoint $c$, pending tool, query action $a$, continuation $\mu$, and the rubrics evaluator defining $q_\ell=r_{\mathrm{term}}(x,\tau_\ell)$. Write $Q(a)=Q^\mu(c,a)$ for the expected fresh terminal score under this definition. For the rubrics score, $\widehat Q_w(a)$ is $\widehat q_g(c,a)$ in Equation~\ref{eq:cache_performance}. Let $Y_j=\bar q_{g,j}$ denote the scored-subtree mean for candidate action $a_j$.

\paragraph{Conditioning and assumptions.}
Fix a probability law for bank construction, continuation, and evaluation before observing their outcomes. Let $\mathcal D$ contain the query checkpoint and actions, candidate actions, selected index sets, availability indicators, leaf-membership index sets, retrieval weights, and configurations. The targets $Q(a)$ and $Q(a_j)$ are fixed given $\mathcal D$. Membership indices describe observation slots, not full terminal artifacts or scores. Expectations use the conditional law of $Y$ given $\mathcal D$. Outcome-dependent selection and availability can shift this law's mean; R3 includes that bias. If $\mathcal D$ determines all scores, the conditional variance is zero.

The discrepancies and bias allowances are finite, nonnegative, $\mathcal D$-measurable bounds that must hold under this conditional law, justified theoretically or independently of the observed bank scores. Probabilities refer to repeated bank generation under this law. An observed bank gives a fixed estimate; deterministic reevaluation of a saved video supplies no independent observation.
\begin{enumerate}
\item[\textbf{R1.}] The retained set $\mathcal I$ is nonempty and $\sum_{j\in\mathcal I}\sigma_j>0$. Conditional on $\mathcal D$, $w_j=\sigma_j/\sum_{h\in\mathcal I}\sigma_h$ is fixed, nonnegative, and sums to one. Each $Y_j$ has a finite second moment. Let $\Sigma_{jh}=\operatorname{Cov}(Y_j,Y_h\mid\mathcal D)$; shared leaves and correlated executions are allowed.
\item[\textbf{R2.}] For discrepancies $d_j\geq0$ and a finite $\mathcal D$-measurable constant $L_r\geq0$, $|Q(a_j)-Q(a)|\leq L_r d_j$ for every retained candidate. No metric or triangle inequality is required. Using $d_j=1-\sigma_j$ requires this value-regularity condition explicitly; the reranker's score range alone does not imply it.
\item[\textbf{R3.}] Candidate means satisfy $|\E[Y_j\mid\mathcal D]-Q(a_j)|\leq\eta_j$, for the conditional bias allowances $\eta_j\geq0$. These allowances include historical continuation mismatch, selective expansion, and score-availability selection. Compatible score schemas alone do not imply $\eta_j=0$.
\end{enumerate}

\begin{rbprop}[Conditional error decomposition and bound]
\label{prop:reward_error}
Under R1--R3, define $b_j=\E[Y_j\mid\mathcal D]-Q(a)$ and $\widehat Q_w(a)=\sum_jw_jY_j$. Then
\begin{align}
\E[(\widehat Q_w(a)-Q(a))^2\mid\mathcal D]
&=(w^\top b)^2+w^\top\Sigma w \nonumber\\
&\leq \left[\sum_jw_j(L_r d_j+\eta_j)\right]^2+w^\top\Sigma w
\;=: B_w(a).
\label{eq:theory_reward_bound}
\end{align}
The equality requires R1 only; R2--R3 supply the upper bound.
\end{rbprop}
\begin{proof}
Write $Y_j=\E[Y_j\mid\mathcal D]+\xi_j$, where $\E[\xi_j\mid\mathcal D]=0$. Since the weights sum to one, $\widehat Q_w(a)-Q(a)=w^\top b+w^\top\xi$. Squaring and taking conditional expectations removes the cross term and gives the stated equality. The triangle inequality and R2--R3 give $|b_j|\leq L_r d_j+\eta_j$. Nonnegative weights then bound $|w^\top b|$ by the weighted sum of these allowances.
\end{proof}

\paragraph{Semantic versus uniform weights.}
For the same retained candidates, let $u_j=1/|\mathcal I|$. Proposition~\ref{prop:reward_error} gives the exact comparison
\begin{equation}
\operatorname{MSE}_{\mathcal D}(w)-\operatorname{MSE}_{\mathcal D}(u)
=(w^\top b)^2-(u^\top b)^2+w^\top\Sigma w-u^\top\Sigma u.
\label{eq:theory_weight_comparison}
\end{equation}
Thus semantic weighting improves conditional mean-squared error whenever its reduction in squared bias exceeds its increase in variance. Concentrating mass on candidates with smaller $L_r d_j+\eta_j$ can reduce the bias bound, while concentration can increase the variance term. If all candidates are unbiased for the query and have independent noise with common variance $v>0$, the error is $v\sum_jw_j^2$, minimized by uniform weights. This special case rules out unconditional dominance. A smaller upper bound alone also does not establish a smaller realized error. Shared leaves require the full covariance term rather than an independence approximation.

\subsection{Action ordering under a fixed score definition}
\label{app:theory_ranking}

\begin{rbcor}[Simultaneous ranking guarantee]
\label{cor:reward_ranking}
Consider a finite set of $m\geq1$ available query actions at one checkpoint, fixed conditional on a common design $\mathcal D$. Assume R1--R3 hold for each action under this common conditional law, and let $B_i$ be finite, nonnegative, $\mathcal D$-measurable bounds satisfying $\E[(\widehat Q_i-Q_i)^2\mid\mathcal D]\leq B_i$ almost surely, as in Proposition~\ref{prop:reward_error}. For a prescribed $0<\delta<1$, choose positive $\mathcal D$-measurable allocations $\delta_i$ with $\sum_{i=1}^m\delta_i\leq\delta$, without inspecting scores beyond the information in $\mathcal D$, and set $\varepsilon_i=\sqrt{B_i/\delta_i}$. With conditional probability at least $1-\delta$, all errors satisfy $|\widehat Q_i-Q_i|\leq\varepsilon_i$. On this event, the following implication holds for every pair:
\begin{equation}
Q_i-Q_j>\varepsilon_i+\varepsilon_j
\quad\Longrightarrow\quad
\widehat Q_i>\widehat Q_j.
\label{eq:theory_ranking_margin}
\end{equation}
For a common error radius $\varepsilon$, a true gap exceeding $2\varepsilon$ is sufficient.
\end{rbcor}
\begin{proof}
For $B_i>0$, Markov's inequality applied to squared error gives $\Pr(|\widehat Q_i-Q_i|>\varepsilon_i\mid\mathcal D)\leq B_i/\varepsilon_i^2=\delta_i$. If $B_i=0$, the error is zero almost surely. A union bound gives the simultaneous event without assuming independence across actions. On that event, $\widehat Q_i-\widehat Q_j\geq Q_i-Q_j-\varepsilon_i-\varepsilon_j>0$ for each stated pair.
\end{proof}

\paragraph{Conditions for a numerical guarantee.}
The $B_i$ must upper-bound the conditional mean-squared errors, including selection bias and the full covariance of reused leaves. Substituting an empirical variance or choosing the error allocation after observing score gaps is not covered by the corollary. If bounds are supplied by independent calibration, condition additionally on that calibration and require the moment bounds to hold simultaneously for all $m$ actions on its validity event. A calibration failure probability $\delta_{\mathrm{cal}}$ then gives overall coverage at least $1-\delta-\delta_{\mathrm{cal}}$ by a further union bound. For example, with $m=5$, $\delta=0.05$, equal allocations, and a common bound $B$, each radius is $10\sqrt B$ and a sufficient pairwise gap is $20\sqrt B$. The result is informative when the justified radii are smaller than the relevant value gaps; it supplies no numerical confidence level from similarity scores alone.

The corollary concerns actions with available estimates; it makes no ordering claim for masked actions. It provides a sufficient separation condition, not a certificate obtained merely from a large predicted spread. For a valid branch action, Equation~\ref{eq:training_reward} gives $Q_R(a)=0.2+0.8Q(a)$ and $\widehat R(a)=0.2+0.8\widehat Q(a)$, with format validity observed exactly. Therefore $|\widehat R-Q_R|=0.8|\widehat Q-Q|$, the conditional reward mean-squared error is bounded by $0.64B_i$, and the simultaneous reward error radius is $0.8\varepsilon_i$. This transfer requires R1--R3 for the complete rubrics score under the same evaluation configuration and availability mask. It introduces no independence assumption among the observations used to compute that score.

\subsection{Perturbation of checkpoint-local advantages}
\label{app:theory_advantage}

Action ordering can be preserved while centered signs change because the group mean moves. We compare the two settings in Equation~\ref{eq:advantage} for the same available actions and reward definition, holding validation and availability fixed. For an available valid branch action, set $R_i=Q_R(a_i)$ and let $\widehat R_i$ be its estimated scalar reward. An available malformed action has both values zero; any other exactly observed validation-only record has identical values in the two vectors. Unavailable actions are excluded from both vectors using the same mask. On a joint event with justified reward-level error radii, their maximum over the available branch actions (zero if there are none) provides $\varepsilon$ for the full group. The following lemma is deterministic conditional on that error bound.

\begin{rblem}[Advantage perturbation]
\label{lem:advantage_perturbation}
Let $n\geq2$ and $\max_i|\widehat R_i-R_i|\leq\varepsilon$. Define $C_i=R_i-\bar R$, $\widehat C_i=\widehat R_i-\overline{\widehat R}$, and the sample standard deviations
\[
s=\left(\frac{\sum_i C_i^2}{n-1}\right)^{1/2},\qquad
\widehat s=\left(\frac{\sum_i\widehat C_i^2}{n-1}\right)^{1/2}.
\]
Set $h_n=2(1-1/n)$ and $\nu_n=\sqrt{n/(n-1)}\,\varepsilon$. Then
\begin{equation}
|\widehat C_i-C_i|\leq h_n\varepsilon,\qquad
|\widehat s-s|\leq\nu_n.
\label{eq:theory_centered_error}
\end{equation}
The first bound applies directly to centering alone. For standardization, let $\epsilon_0>0$ denote the numerical $\epsilon$ in Equation~\ref{eq:advantage} (default $10^{-6}$). Define $A_i=C_i/(s+\epsilon_0)$ and $\widehat A_i=\widehat C_i/(\widehat s+\epsilon_0)$. Then
\begin{equation}
|\widehat A_i-A_i|
\leq \frac{(h_n+\sqrt{n-1})\,\varepsilon}
{\max\{s,\widehat s\}+\epsilon_0}.
\label{eq:theory_normalized_error}
\end{equation}
For either setting, $|C_i|>h_n\varepsilon$ guarantees that the estimated and target advantages have the same sign.
\end{rblem}
\begin{proof}
Let $e_i=\widehat R_i-R_i$. Then
\[
\widehat C_i-C_i=(1-1/n)e_i-\frac1n\sum_{j\ne i}e_j,
\]
whose absolute value is at most $2(1-1/n)\varepsilon$. The centering matrix $H=I-\mathbf1\mathbf1^\top/n$, with all-ones vector $\mathbf1$, is an orthogonal projection, so the reverse triangle inequality gives
\[
|\widehat s-s|\leq\frac{\|He\|_2}{\sqrt{n-1}}
\leq\frac{\|e\|_2}{\sqrt{n-1}}\leq\nu_n.
\]
Since $C$ sums to zero, $C_i^2=(\sum_{j\ne i}C_j)^2\leq(n-1)(\|C\|_2^2-C_i^2)$. Thus $|C_i|\leq(n-1)s/\sqrt n$ and $|A_i|\leq(n-1)/\sqrt n$. The same argument bounds $|\widehat A_i|$. Direct subtraction gives two equivalent expressions,
\[
\widehat A_i-A_i
=\frac{\widehat C_i-C_i-A_i(\widehat s-s)}{\widehat s+\epsilon_0}
=\frac{\widehat C_i-C_i-\widehat A_i(\widehat s-s)}{s+\epsilon_0}.
\]
Both numerators have magnitude at most $h_n\varepsilon+(n-1)\nu_n/\sqrt n=(h_n+\sqrt{n-1})\varepsilon$. Taking the larger denominator proves Equation~\ref{eq:theory_normalized_error}. The centered-error bound preserves the sign whenever $|C_i|>h_n\varepsilon$, since both denominators are positive.
\end{proof}

The bound remains defined even at a tie. It can be loose when both standard deviations are small. Corollary~\ref{cor:reward_ranking} gives one way to control absolute errors jointly. The following result isolates the part of those errors that survives centering.

\begin{rbcor}[Sensitivity to differences in reward error]
\label{cor:relative_error}
Fix the same $n\geq2$ available actions as in Lemma~\ref{lem:advantage_perturbation}. Let $e_i=\widehat R_i-R_i$ and $\Delta_e=\max_i e_i-\min_i e_i$. Then
\begin{align}
\widehat C_i-C_i &= e_i-\bar e, \nonumber\\
|\widehat C_i-C_i| &\leq (1-1/n)\Delta_e,\qquad
|\widehat s-s|\leq \tfrac12\sqrt{n/(n-1)}\,\Delta_e .
\label{eq:relative_error}
\end{align}
For the same $\epsilon_0>0$, the standardized advantages satisfy
\begin{equation}
|\widehat A_i-A_i|\leq
\frac{(1-1/n+\tfrac12\sqrt{n-1})\,\Delta_e}{\max\{s,\widehat s\}+\epsilon_0}.
\label{eq:relative_standardized}
\end{equation} If $\Delta_e=0$, both forms of advantage are exact, even at $s=0$. A target gap $R_i-R_j>\Delta_e$ preserves the ordering of that pair. A centered margin $|C_i|>(1-1/n)\Delta_e$ preserves the sign of action $i$'s advantage.
\end{rbcor}
\begin{proof}
Subtracting the group means gives the identity. In $e_i-\bar e=n^{-1}\sum_{j\ne i}(e_i-e_j)$, each of the $n-1$ differences has magnitude at most $\Delta_e$. Put $b=(\max_i e_i+\min_i e_i)/2$. Subtracting $b$ from every estimated reward changes neither the centered vector nor its sample standard deviation. The maximum absolute error after this shift is $\Delta_e/2$. Applying Lemma~\ref{lem:advantage_perturbation} to the shifted vector with $\varepsilon=\Delta_e/2$ gives both the scale and standardized bounds. Finally, the error in a pairwise gap is $e_i-e_j$, and both advantage denominators are positive.
\end{proof}

\paragraph{When can the bank produce a common offset?}
Consider $n\geq2$ available actions, all valid and scored. Hold retrieval sets, weights, and availability fixed. Adding a common offset to all candidate means in the union shifts every rubrics estimate by that offset because each weight vector sums to one. The corresponding reward shift is common and hence cancels. For candidate-specific shifts $v$, the change in the estimated rubrics gap between $a$ and $b$ is $(w(a)-w(b))^\top v$ by Equation~\ref{eq:feedback_difference_supp}. Different weights can therefore distinguish actions and also transmit differences in candidate errors.

A malformed action retains its observed zero, so a shift confined to valid actions need not cancel in a mixed group. Singletons use an uncentered update. The result compares fixed masks and does not control changes in availability, clipping, or the KL term. The observed spread of predictions in Table~\ref{tab:offline_ablation} does not determine $\Delta_e$, which also depends on the unknown targets.

\paragraph{How shared observations enter the error.}
Under the common conditional design $\mathcal D$ in Appendix~\ref{app:theory_ranking}, fix a set of $n\geq2$ available siblings, all valid and scored. Index the union of their retained candidates. Let $Y$ be the vector of subtree means on this union, $\Sigma=\operatorname{Cov}(Y\mid\mathcal D)$, and $w_i$ the normalized weights of action $i$ extended by zeros. Write $Q_i=Q^\mu(c,a_i)$, $d_{ij}=w_i-w_j$, and $u_i=w_i^\top\E[Y\mid\mathcal D]-Q_i$. Then the conditional mean squared error of the centered rewards satisfies
\begin{equation}
\frac{1}{n}\E\!\left[\sum_i(\widehat C_i-C_i)^2\,\middle|\,\mathcal D\right]
=\frac{0.8^2}{n^2}\sum_{i<j}
\left[(u_i-u_j)^2+d_{ij}^{\top}\Sigma d_{ij}\right].
\label{eq:relative_mse}
\end{equation}
Indeed, $\sum_i(e_i-\bar e)^2=n^{-1}\sum_{i<j}(e_i-e_j)^2$. Each difference $e_i-e_j=0.8[d_{ij}^\top Y-(Q_i-Q_j)]$ has conditional mean $0.8(u_i-u_j)$ and variance $0.8^2d_{ij}^\top\Sigma d_{ij}$. Substitution gives the identity without assuming independent leaves.

Equation~\ref{eq:relative_mse} concerns the centered numerator. Equation~\ref{eq:relative_standardized} also accounts for the change in scale. Since $d_{ij}^\top\mathbf 1=0$, a fluctuation shared equally by all candidate means contributes no variance to the comparison. Other fluctuations can be correlated in either direction. Identical weights also remove this variance term, but then the two predictions coincide even if $Q_i\ne Q_j$. In that case the squared bias of the predicted gap is the entire squared target gap on the rubrics scale. Thus a smaller variance term alone does not establish a better ordering.

\subsection{Frontier compression and pruning}
\label{app:theory_tree}

\paragraph{Frontier assumptions.}
Fix one root task, a finite continuing frontier, its realized partition into clusters, and the continuation/evaluator configuration. Let $q_i\geq0$ be the normalized proposal masses in Equation~\ref{eq:frontier_mass}, with $\sum_iq_i=1$, and let $V_i\in[0,R_{\max}]$ be the expected fresh continuation score from checkpoint $i$. These are empirical proposal masses, not a claim about the deployed policy's state distribution. Use the symmetric construction similarity $S_{\mathrm{rep}}(i,j)=S_{\mathrm{rep}}(j,i)\in[-1,1]$, with diagonal entries one. Set $d(i,j)=1-S_{\mathrm{rep}}(i,j)$, and assume that, within each cluster,
\begin{equation}
|V_i-V_j|\leq L_c\sqrt{d(i,j)}+\zeta
\label{eq:theory_frontier_smoothness}
\end{equation}
for finite $L_c,\zeta\geq0$, uniformly over within-cluster pairs. For unit embeddings, $1-\cos(u,v)=\|u-v\|_2^2/2$, so the square-root dependence is compatible with ordinary Lipschitz variation in embedding distance. The residual $\zeta$ permits distinct execution states with identical semantic projections to have different values. It bounds value variation not captured by those projections, including the case $d(i,j)=0$. Neither $L_c$ nor $\zeta$ is determined by the semantic admission thresholds; this is an additional value-regularity assumption, and $d$ need not be a metric.

For each cluster define $M_C=\sum_{i\in C}q_i$ and omit zero-mass clusters from representative selection. For retained clusters $\mathcal S$ and real representatives $r_C\in C$, define the retained mass $p_{\mathcal S}=\sum_{C\in\mathcal S}M_C>0$, and weighted distortion
\[
D_{\mathcal S}=\sum_{C\in\mathcal S}\sum_{i\in C}q_i d(i,r_C).
\]
Compare the full-frontier mean $\bar V=\sum_iq_iV_i$ with the normalized representative mean $\widetilde V=p_{\mathcal S}^{-1}\sum_{C\in\mathcal S}M_CV_{r_C}$. This normalization defines an analysis statistic; it does not change the algorithm's inherited cluster masses.

\begin{rbprop}[Frontier compression error]
\label{prop:frontier_error}
Under the frontier assumptions,
\begin{equation}
|\bar V-\widetilde V|
\leq L_c\sqrt{p_{\mathcal S}D_{\mathcal S}}+p_{\mathcal S}\zeta+(1-p_{\mathcal S})R_{\max}.
\label{eq:theory_frontier_bound}
\end{equation}
If every within-cluster pair satisfies the prefix and stage admission thresholds in Equation~\ref{eq:cluster_admission}, define $\Delta_\tau=1-(\tau_{\mathrm{pre}}+\tau_{\mathrm{stage}})/2\geq0$. Then $D_{\mathcal S}\leq p_{\mathcal S}\Delta_\tau$, and the right-hand side of Equation~\ref{eq:theory_frontier_bound} is at most $L_cp_{\mathcal S}\sqrt{\Delta_\tau}+p_{\mathcal S}\zeta+(1-p_{\mathcal S})R_{\max}$.
\end{rbprop}
\begin{proof}
Let $V_{\mathrm{keep}}=p_{\mathcal S}^{-1}\sum_{C\in\mathcal S}\sum_{i\in C}q_iV_i$. Value regularity and the weighted Cauchy--Schwarz inequality give
\begin{align*}
p_{\mathcal S}|V_{\mathrm{keep}}-\widetilde V|
&\leq L_c\sum_{C\in\mathcal S}\sum_{i\in C}q_i\sqrt{d(i,r_C)}+p_{\mathcal S}\zeta\\
&\leq L_c\sqrt{p_{\mathcal S}D_{\mathcal S}}+p_{\mathcal S}\zeta.
\end{align*}
When $p_{\mathcal S}<1$, let $V_{\mathrm{drop}}$ be the normalized mean over discarded checkpoints. Since both $V_{\mathrm{drop}}$ and $\widetilde V$ lie in $[0,R_{\max}]$, use $\bar V=p_{\mathcal S}V_{\mathrm{keep}}+(1-p_{\mathcal S})V_{\mathrm{drop}}$ and the triangle inequality to obtain Equation~\ref{eq:theory_frontier_bound}. When $p_{\mathcal S}=1$, the discarded term is absent and the first inequality suffices. Finally, joint admission implies $S_{\mathrm{rep}}(i,r_C)\geq(\tau_{\mathrm{pre}}+\tau_{\mathrm{stage}})/2$; summing the resulting discrepancy bound with weights $q_i$ proves the last statement.
\end{proof}

\begin{rbprop}[Optimality of the component choices]
\label{prop:frontier_choices}
For a fixed partition and retained set, the weighted medoids in Equation~\ref{eq:representative} minimize $D_{\mathcal S}$ among real checkpoint representatives, and hence minimize the representative-dependent term of Equation~\ref{eq:theory_frontier_bound} for fixed $p_{\mathcal S},L_c,\zeta$. For a fixed number $J$ of retained clusters, selecting the $J$ largest masses maximizes $p_{\mathcal S}$ and minimizes the discarded-mass term in Equation~\ref{eq:theory_frontier_bound}. If $j_\rho\leq B_f$, Equation~\ref{eq:frontier_pruning} achieves mass at least $\rho$ with the smallest possible number of clusters. If $B_f<j_\rho$, it achieves the largest possible mass using at most $B_f$ clusters, though that mass is below $\rho$.
\end{rbprop}
\begin{proof}
For each cluster, $\sum_{i\in C}q_i d(i,r)=M_C-\sum_{i\in C}q_iS_{\mathrm{rep}}(i,r)$. Minimizing this expression over $r\in C$ is exactly the weighted-medoid rule; the choices separate across retained clusters. For mass selection, replacing a selected smaller-mass cluster with an unselected larger-mass cluster cannot decrease the sum. Repeating this exchange proves that every size-$J$ subset has mass no larger than the sorted prefix of length $J$. No prefix shorter than $j_\rho$ reaches $\rho$, so no other subset of that smaller size can do so either. The same exchange argument applies when the cap restricts selection to $B_f$ clusters.
\end{proof}

These optimality statements apply separately to representative distortion and retained mass. Top-mass selection need not minimize the full bound when clusters have different distortion, and the result is conditional on the realized greedy partition rather than an optimality theorem for clustering. Equation~\ref{eq:theory_frontier_bound} compares two summaries of one frontier; it does not identify the subsequently generated trees, their execution costs, or the quality of a trained deployment policy. The constants $L_r,L_c,\zeta,\eta_j$ and covariance terms require independent evidence to give numerical guarantees. The prospective tests in Appendix~\ref{app:evaluation} would assess how these conditional results relate to action-ranking accuracy and the quality--cost tradeoff.

\end{document}